\documentclass[10pt,twocolumn,letterpaper]{article}
\ifdefined\pdfminorversion
\fi
\usepackage[pagenumbers]{cvpr}
\usepackage[T1]{fontenc}
\usepackage{amsmath,amssymb,amsthm,booktabs,multirow,array}
\usepackage{graphicx}
\usepackage{colortbl}
\usepackage{microtype}
\usepackage{enumitem}
\definecolor{cvprblue}{rgb}{0.21,0.49,0.74}
\usepackage[pagebackref,breaklinks,colorlinks,allcolors=cvprblue]{hyperref}

\DeclareMathOperator*{\argmin}{arg\,min}
\DeclareMathOperator*{\argmax}{arg\,max}

\newcommand{\R}{\mathbb{R}}

\title{CARL: Learning Calibratable EEG Representations\\for Cross-Subject EEG-to-Image Retrieval}
\hypersetup{pdftitle={CARL: Learning Calibratable EEG Representations for Cross-Subject EEG-to-Image Retrieval}}
\author{%
  Lukun Wu\textsuperscript{1}\quad
  Ziqi Ren\textsuperscript{1}\quad
  Kaifan Zhang\textsuperscript{1}\quad
  Ruiyang Xia\textsuperscript{2}\quad
  Yan Gao\textsuperscript{3}\quad
  Jie Li\textsuperscript{1,*}\\[4pt]
  {\normalsize \textsuperscript{1}Xidian University\quad
  \textsuperscript{2}Chongqing University of Posts and Telecommunications\quad
  \textsuperscript{3}Northwest University}\\[2pt]
  {\small Lukun Wu (\href{mailto:lkwu@stu.xidian.edu.cn}{\textnormal{lkwu@stu.xidian.edu.cn}})\qquad
  \textsuperscript{*}Corresponding author: Jie Li (\href{mailto:leejie@mail.xidian.edu.cn}{\textnormal{leejie@mail.xidian.edu.cn}})}%
}
\newcommand{\CARLAuthorNames}{Lukun Wu, Ziqi Ren, Kaifan Zhang, Ruiyang Xia, Yan Gao, Jie Li}
\hypersetup{pdfauthor={\CARLAuthorNames}}

\makeatletter
\let\CARLTitleBlock\@maketitle
\newcommand{\CARLSupplementTitle}{%
  \begingroup
  \def\@title{\thetitle\\Supplementary Material}%
  \def\@author{\CARLAuthorNames}%
  \twocolumn[\CARLTitleBlock]%
  \endgroup
}
\makeatother
\begin{document}
\pdfbookmark[0]{CARL}{main-paper}
\makeatletter
\def\@maketitle{%
  \newpage\null\vskip 12pt
  \begin{center}
    {\Large\bfseries\@title\par}
    \vspace*{11pt}
    {\large\lineskip .5em\begin{tabular}[t]{c}\@author\end{tabular}\par}
    \vskip .5em\vspace*{6pt}
  \end{center}}
\makeatother
\maketitle
% ---- sections/00_abstract ----
% XeTeX lacks pdfTeX font expansion. Keep the main paper on eight pages.
\ifdefined\XeTeXversion\linespread{0.98}\selectfont\fi
\begin{abstract}
Practical cross-subject EEG-to-image retrieval requires adapting to new subjects with little or no paired calibration data. Recent methods mainly focus on test-time calibration, leaving the role of source training in subsequent calibration underexplored. We propose \textbf{Calibration-Aware Representation Learning (CARL)}, which jointly trains shared EEG encoders and subject-specific rotations. The rotations handle orientation differences across subjects, making encoder outputs easier to calibrate for new subjects. With paired calibration data from a new subject, we freeze the encoders and learn target rotations to adjust feature orientation. To improve label-free calibration, we introduce \textbf{Progressive Soft Alignment (PSA)}, which alternates soft correspondence estimation and orthogonal fitting using test queries and candidate images. This transductive procedure also refines alignment after paired calibration. On THINGS-EEG2, CARL with PSA achieves 71.72\% Top-1 accuracy in label-free 200-way retrieval, exceeding SCORE's published result by \textbf{18.49} percentage points. With 2,000 calibration pairs, accuracy reaches 89.27\%. Ablations and representation analyses provide empirical support for the proposed mechanisms, while MEG experiments reveal limitations in CARL's transferability. We will release the source code upon publication.
\end{abstract}
% ---- figures_motivation_firstpage ----
\begin{figure}[t]
\centering
\includegraphics[width=\linewidth,pagebox=cropbox,clip]{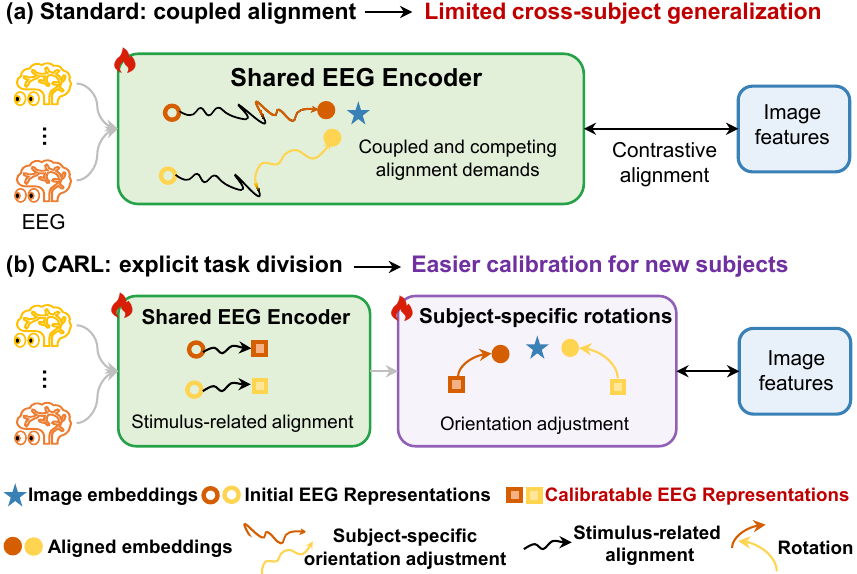}
\caption{\textbf{Motivation for CARL.} (a) Standard source training couples stimulus-related alignment and subject-specific orientation adjustment in a shared EEG encoder. (b) CARL assigns orientation adjustment to learnable subject-specific rotations to learn EEG representations that are easier to calibrate for new subjects. Colors denote subjects viewing the same stimulus.}
\label{fig:motivation}
\end{figure}
% ---- sections/01_introduction ----
\section{Introduction}
Visual neural decoding aims to recover perceived content from brain activity, with potential applications in brain--computer interfaces. Electroencephalography (EEG) has attracted growing interest in this area for its non-invasive recording, high temporal resolution, and portability. Large datasets pair images with evoked EEG responses~\cite{gifford2022large}, supporting recognition and retrieval of unseen stimuli through EEG--image alignment~\cite{du2023bravl,song2024nice}. These resources and advances in visual supervision and alignment have improved within-subject retrieval~\cite{wei2024mb2c,wu2025ubp,wu2026ats,wu2026dtha}.

However, strong within-subject performance does not ensure reliable retrieval for new subjects. Collecting extensive data and training a separate model for each subject limits practical use. New subjects may provide little or no paired calibration data, while differences in EEG responses make shared EEG encoders difficult to transfer. SATTC and SCORE improve cross-subject retrieval through label-free test-time calibration~\cite{huang2026sattc,cui2026score}. We aim to support both label-free and calibration-assisted cross-subject deployment.

To support both settings, we examine how source training can prepare representations for new-subject calibration. Standard source training aligns responses from different subjects with common image features through a shared EEG encoder (Fig.~\ref{fig:motivation}(a)). The encoder must support both stimulus-related alignment and subject-specific orientation adjustment, creating potentially competing demands. Coupling these tasks can limit transfer to new subjects.

SCORE shows that representations across subjects can retain related stimulus structure while differing in coordinate orientation~\cite{cui2026score}. Motivated by this observation, we propose \textbf{Calibration-Aware Representation Learning (CARL)} to learn EEG representations that are easier to calibrate for new subjects (Fig.~\ref{fig:motivation}(b)). CARL jointly trains shared EEG encoders and learnable subject-specific rotations. The rotations handle orientation adjustment while preserving within-subject feature geometry.

For a new subject, paired calibration data allow us to learn a subject-specific rotation while keeping the encoder fixed. Without such data, calibration must rely on correspondences inferred from test queries and candidate images. SCORE fits an orthogonal map using confidence-weighted, single-candidate pseudo-matches~\cite{cui2026score}. Incorrect matches can bias the map, while discarding ambiguous queries may remove useful evidence. To improve label-free calibration, we introduce \textbf{Progressive Soft Alignment (PSA)}, which retains weights over multiple candidates and alternates correspondence estimation with orthogonal fitting. PSA also refines alignment after paired calibration.

Our contributions can be summarized as follows:
\begin{itemize}[leftmargin=*,itemsep=2pt,topsep=3pt]
\item We introduce CARL to learn EEG representations for subsequent calibration through joint training of shared encoders and subject-specific rotations.
\item We propose PSA to improve label-free alignment through iterative soft correspondence estimation and orthogonal fitting, with further refinement after paired calibration.
\item Experiments and analyses demonstrate EEG retrieval gains, support the proposed mechanisms, and identify limits to CARL's transferability on MEG. Our work offers a new perspective on cross-subject neural decoding through representation learning designed for subsequent calibration.
\end{itemize}
% ---- sections/02_related ----
\section{Related Work}
\paragraph{Source training for EEG-to-image retrieval.}
EEG visual decoding has progressed from classification~\cite{spampinato2017deep} to unseen-category recognition with BraVL~\cite{du2023bravl} and contrastive retrieval with NICE~\cite{song2024nice}. Later work improves EEG encoding~\cite{li2024visual}, cross-modal alignment~\cite{wei2024mb2c,chen2026visual}, and visual~\cite{wu2025ubp,liu2026visualeeg,zhang2026neurobridge,wu2026ats,wu2026dtha} or multimodal supervision~\cite{song2025recognizing,zhang2025cognitioncapturer}. Most of these methods are not specifically designed for cross-subject transfer. Recent source-training designs include subject-dependent visual targets in SAMGA~\cite{jiang2026samga} and recovery-aware training in SCORE~\cite{cui2026score}. However, these designs do not explicitly separate stimulus-related alignment from subject-specific orientation adjustment during source training. CARL assigns the latter to learnable subject-specific rotations, aiming to produce EEG representations that are easier to calibrate for new subjects.

\paragraph{Calibration settings for new subjects.}
SATTC and SCORE focus on label-free cross-subject EEG-to-image retrieval, where the new subject provides no paired calibration data~\cite{huang2026sattc,cui2026score}. SATTC adjusts feature distributions and similarity scores, while SCORE estimates an orthogonal correction. Transfer with limited paired calibration data remains outside their scope, despite its practical value. MindEye2 and MindCross demonstrate the potential of limited-data adaptation in fMRI decoding and video reconstruction, respectively~\cite{scotti2024mindeye2,liu2026mindcross}. We address both label-free and calibration-assisted EEG retrieval using CARL representations, applying PSA in both settings and learning a target rotation with the encoder fixed when pairs are available.

\paragraph{Correspondence-based representation alignment.}
Test-time calibration can estimate a feature-space correction from inferred EEG--image correspondences. Orthogonal Procrustes analysis and hyperalignment align matched representations while preserving their internal geometry~\cite{schonemann1966generalized,haxby2011common}. Iterative embedding alignment further refines inferred correspondences and orthogonal maps~\cite{conneau2018word}. However, fitting maps from single-candidate pseudo-matches, as in SCORE~\cite{cui2026score}, can propagate matching errors into alignment. Building on entropy-regularized optimal transport~\cite{cuturi2013sinkhorn}, PSA retains weights over multiple candidates and alternates soft correspondence estimation with orthogonal fitting, allowing ambiguous queries to contribute to alignment.
% ---- figures_overview ----
\begin{figure*}[t]
\centering
\includegraphics[width=\linewidth,pagebox=cropbox,clip]{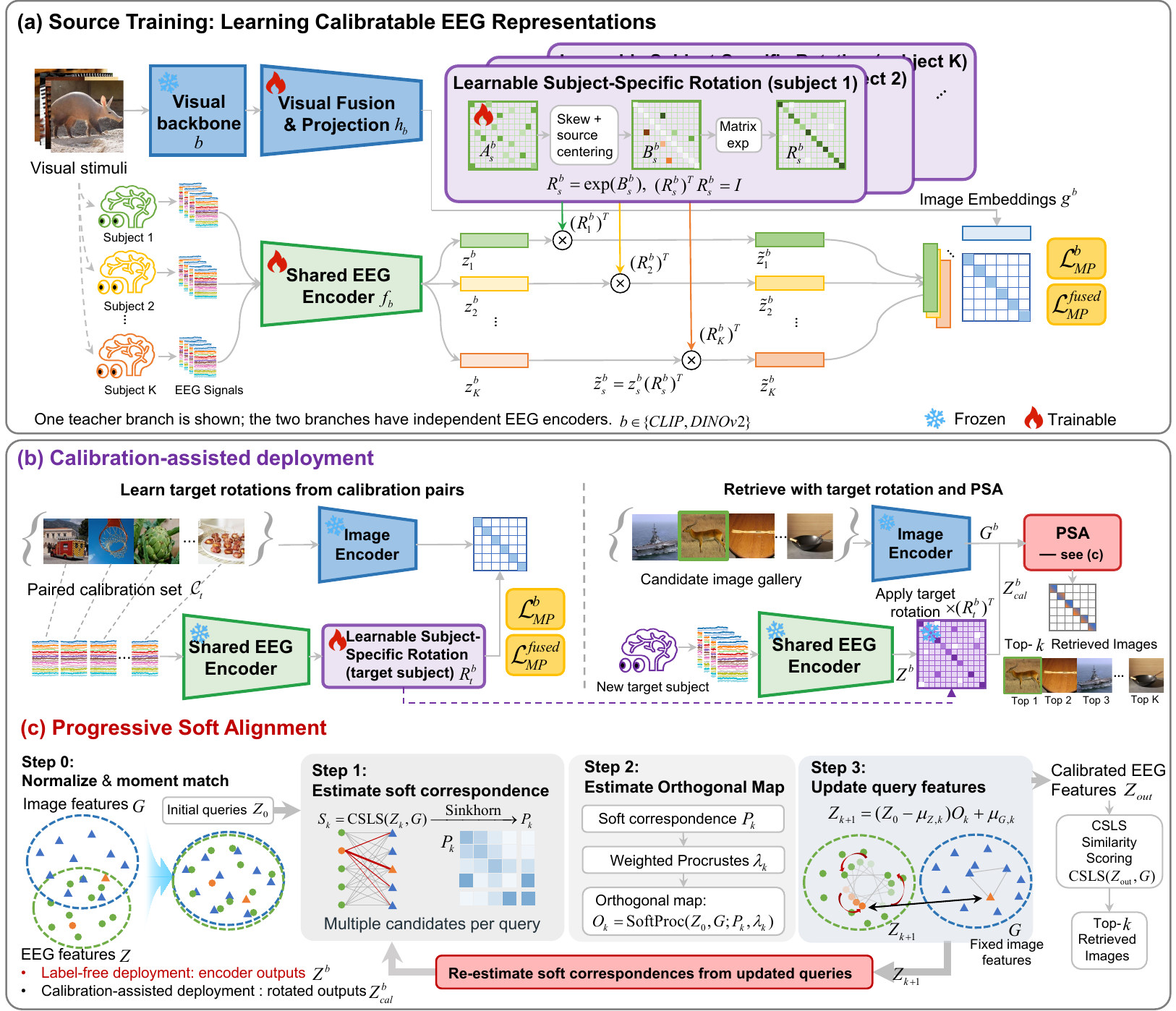}
\caption{\textbf{Overview of CARL and PSA.} (a) Source training jointly learns shared EEG encoders and subject-specific rotations. (b) Paired calibration learns target rotations to align EEG and image features while keeping the feature extractors frozen. (c) PSA iteratively refines alignment through soft correspondence estimation and orthogonal fitting, with or without paired calibration.}
\label{fig:overview}
\end{figure*}
% ---- sections/03_method ----
\section{Methodology}
\subsection{Problem setup and overview}
We study cross-subject EEG-to-image retrieval, which aims to retrieve the corresponding stimulus image from a candidate gallery given a new subject's EEG response. Following prior work~\cite{huang2026sattc,cui2026score}, we adopt a leave-one-subject-out (LOSO) protocol: one subject $t$ is held out as the target subject, and the others form the set of source subjects $\mathcal S$. Source training uses only paired EEG--image data from the source subjects' training splits.

We consider two deployment settings. \textbf{Label-free deployment} follows prior work and uses no paired calibration data from the target subject. \textbf{Calibration-assisted deployment} additionally uses a calibration set $\mathcal C_t$ of $m$ EEG--image pairs from the target subject's training split. The test concepts are disjoint from those used for source training and paired calibration. In both settings, the method receives test EEG queries and candidate images without knowing which image elicited each EEG response. Calibration budgets and sampling are detailed in Sec.~\ref{sec:data_protocol}.

Our implementation uses two visual teachers (Sec.~\ref{sec:data_protocol}); for clarity, we describe the method in one EEG--image feature space. For an EEG response $x_{s,i}$ from subject $s$ to image $I_i$, the shared EEG encoder $f$ and visual module $h$ produce row vectors
\begin{equation}
 z_{s,i}=f(x_{s,i})\in\R^d,\qquad g_i=h(I_i)\in\R^d.
\label{eq:features}
\end{equation}
Matrices $Z$ and $G$ stack EEG and image features as rows, respectively.

During source training (Fig.~\ref{fig:overview}(a)), CARL jointly learns the shared EEG encoder and subject-specific rotations. For a new subject, the feature extractors remain fixed. When calibration pairs are available, we learn a target rotation before applying PSA (Fig.~\ref{fig:overview}(b)); otherwise, PSA uses the encoder outputs directly.

\subsection{Calibration-aware representation learning}
\paragraph{Learnable subject-specific rotations.}
CARL assigns subject-specific orientation adjustment to learnable rotations at the shared EEG encoder output (Fig.~\ref{fig:overview}(a)):
\begin{equation}
 \widetilde z_{s,i}=z_{s,i}R_s^\top,\qquad R_s^\top R_s=I_d.
\label{eq:frame}
\end{equation}
Here $\widetilde z$ denotes the rotated EEG feature, and each subject uses the same $R_s$ for all stimuli. Orthogonality preserves pairwise inner products and distances between that subject's encoder outputs, allowing orientation adjustment without scaling or shearing.

To retain this geometric constraint throughout training, we parameterize each rotation using a trainable matrix $A_s\in\R^{d\times d}$:
\begin{equation}
\begin{aligned}
D_s&=\tfrac12\big(A_s-A_s^\top\big),\\
B_s&=D_s-\tfrac1{|\mathcal S|}\sum_{u\in\mathcal S}D_u,\\
R_s&=\exp(B_s).
\end{aligned}\label{eq:sourcegenerator}
\end{equation}
Centering the skew-symmetric generators across source subjects removes their common component. Since $B_s$ remains skew-symmetric, its matrix exponential gives a proper rotation. We initialize $A_s=0$, so training starts with $R_s=I_d$, i.e., no rotation.

\paragraph{Multi-positive contrastive alignment.}
Contrastive learning trains the EEG encoder to associate responses with their stimulus images by increasing the similarity of matching EEG--image pairs relative to nonmatching pairs. A cross-subject batch can contain EEG responses from several subjects to the same stimulus image. We treat all such responses as positives for that image~\cite{khosla2020supervised,cui2026score}. For a batch of $N$ paired samples, let $y_i$ denote the stimulus image identity of pair $i$. The set $\mathcal P(i)=\{j\in\{1,\ldots,N\}:y_j=y_i\}$ contains all batch indices with the same image, including $i$. Define $C_{ij}=\langle\widehat{\widetilde z}_i,\widehat g_j\rangle/\tau$ as the logit between EEG $i$ and image $j$, where hats denote unit normalization and $\tau$ is the temperature. The bidirectional objective is
\begin{equation}
\begin{split}
\mathcal L_{\rm MP}=-\frac1N\sum_{i=1}^N\frac1{|\mathcal P(i)|}\sum_{j\in\mathcal P(i)}
\bigg[&\log\frac{e^{C_{ij}}}{\sum_{\ell=1}^N e^{C_{i\ell}}}\\[-2pt]
+&\log\frac{e^{C_{ji}}}{\sum_{\ell=1}^N e^{C_{\ell i}}}\bigg].
\end{split}\label{eq:mp}
\end{equation}
The first term retrieves images from EEG; the second retrieves EEG responses from images. Their denominators include all $N$ candidates, indexed by $\ell$. The loss jointly optimizes the shared EEG encoder, subject-specific rotations, and trainable parts of the visual module. Its application in the experimental backbone is detailed in Sec.~\ref{sec:data_protocol}.

\paragraph{Calibration-assisted deployment.}
The rotations learned during source training are specific to the source subjects and are not reused for a new subject. We retain and freeze the learned EEG encoder and visual module, and learn a target rotation $R_t$ from $\mathcal C_t=\{(x_{t,i},I_i)\}_{i=1}^{m}$. We initialize $A_t=0$, so the target rotation starts from the identity mapping:
\begin{equation}
\begin{aligned}
R_t&=\exp\!\big(\tfrac12[A_t-A_t^\top]\big),\\
z_{{\rm cal},i}&=z_{t,i}R_t^\top.
\end{aligned}\label{eq:targetrotation}
\end{equation}
As there is only one target subject, no across-subject centering is applied. We optimize only $A_t$ using the same contrastive objective as in source training (Eq.~\eqref{eq:mp}). After calibration, we fix $R_t$ and apply it to the new subject's test EEG features before PSA (Fig.~\ref{fig:overview}(b)).

\paragraph{Label-free deployment.}
Without paired calibration data, we keep the feature extractors frozen and apply PSA directly to the new subject's EEG encoder outputs $z_{t,i}$, without learning a target rotation.

\subsection{Progressive soft alignment}
PSA aligns test EEG features to candidate image features without knowing which image elicited each response. It alternates between estimating weighted candidate matches and fitting one orthogonal map for all queries. The updated features guide the next matching step (Fig.~\ref{fig:overview}(c)). Both deployment settings use this transductive procedure, with the feature extractors and image features fixed.

\paragraph{Step 0: normalize and match moments.}
The input $Z$ contains the test EEG features, after target rotation when calibration pairs are available. Before orthogonal fitting, we reduce scale and offset differences by normalizing feature vectors and matching coordinate-wise EEG statistics to those of the image features:
\begin{equation}
Z_0=\frac{\widehat Z-\mu_{\widehat Z}}{\sigma_{\widehat Z}+\epsilon}
\odot(\sigma_{\widehat G}+\epsilon)+\mu_{\widehat G}.
\label{eq:moments}
\end{equation}
Here $\mu$ and $\sigma$ denote means and standard deviations across samples, $\epsilon$ ensures numerical stability, and operations are elementwise. $Z_0$ is the fixed initial query matrix; $Z_k$ denotes the current queries at round $k$. Below, $G$ denotes the normalized image features.

\paragraph{Step 1: estimate soft correspondence.}
We score all query--image pairs using CSLS~\cite{conneau2018word}:
\begin{equation}
S_{k,ij}=2\cos(z_{k,i},g_j)-r_G(z_{k,i})-r_Z(g_j).
\label{eq:csls}
\end{equation}
Here $r_G$ and $r_Z$ average similarities to neighbors in the other modality. We convert the similarity scores $S_k$ into a nonnegative matrix $P_k$ of weighted candidate matches, where $(P_k)_{ij}$ determines the contribution of pair $(i,j)$ to fitting the map:
\begin{equation}
P_k=\argmax_{\substack{P\ge0,\;P\mathbf1=\mathbf1\\P^\top\mathbf1=\mathbf1}}
\sum_{i,j}P_{ij}S_{k,ij}+\eta_k H(P),
\label{eq:assignment}
\end{equation}
Here $H(P)=-\sum_{i,j}P_{ij}\log P_{ij}$. The first term favors high-scoring pairs, while entropy allows weight to be shared among alternative matches. The unit row and column sums assign equal total weight to every query and image, using the benchmark's one-query-per-image structure without knowing the pair identities. Sinkhorn normalization~\cite{cuturi2013sinkhorn} approximately solves this objective. A predefined schedule decreases $\eta_k$ to allow more concentrated weights in later rounds (Sec.~\ref{supp:implementation} of the supplementary material). The role of CSLS under these constraints is discussed in Sec.~\ref{supp:fitting}.

\paragraph{Step 2: estimate an orthogonal map.}
Using $P_k$, we fit a single orthogonal map $O_k$ from $Z_0$ to the image feature space. Let $\mu_{Z,k}$ and $\mu_{G,k}$ be the centers of $Z_0$ and $G$, weighted by the row and column sums of $P_k/n$, respectively, where $n$ is the query count:
\begin{equation}
\begin{split}
O_k=\argmin_{O^\top O=I_d}\; &\frac1n\sum_{i,j}(P_k)_{ij}
\big\|(z_{0,i}-\mu_{Z,k})O\\[-3pt]
&\quad -(g_j-\mu_{G,k})\big\|_2^2
+\lambda_k\|O-I_d\|_F^2.
\end{split}\label{eq:softmap}
\end{equation}
Thus, all queries contribute through their weighted candidate matches. Orthogonality preserves pairwise distances in $Z_0$, while $\lambda_k$ controls the penalty on deviations from the identity map. We solve this weighted Procrustes problem by SVD (Sec.~\ref{supp:fitting}).

\paragraph{Step 3: update queries and repeat.}
We update the EEG query features:
\begin{equation}
Z_{k+1}=(Z_0-\mu_{Z,k})O_k+\mu_{G,k}.
\label{eq:update}
\end{equation}
The updated $Z_{k+1}$ is used to estimate $P_{k+1}$, allowing later rounds to revise earlier pairings. Each map is refitted from the fixed $Z_0$ using the new correspondence weights.

\paragraph{Final retrieval.}
After eight rounds, we refit with the last correspondence weights and reduced identity regularization to obtain $Z_{\rm out}$ (Sec.~\ref{supp:fitting}). We rank candidates independently for each query using $\operatorname{CSLS}(Z_{\rm out},G)$, which down-weights images broadly similar to many queries.
% ---- sections/04_experiments ----
\section{Experiments and Analysis}
\subsection{Data and evaluation protocol}
\label{sec:data_protocol}
\paragraph{Data splits.}
We evaluate on THINGS-EEG2~\cite{gifford2022large} and THINGS-MEG~\cite{hebart2023things}, using the processed splits in Table~\ref{tab:data}. Within each subject, EEG/MEG responses are averaged across repetitions of the same stimulus image. Source training uses only source subjects' training splits. Paired calibration samples nested subsets of 5, 10, 20, 50, 100, 200, 500, and 1,654 concepts from the target subject's training split, including all images from each selected concept. Each concept provides ten EEG or twelve MEG pairs. Source training and calibration may share images across subjects, but both exclude all test concepts. Each test set contains 200 candidate images and one averaged EEG/MEG query per image. Label-free deployment uses no paired calibration set from the target subject. Preprocessing is detailed in Sec.~\ref{supp:implementation} of the supplementary material.
% ---- tables/datasets ----
\begin{table}[t]
\centering\small\setlength{\tabcolsep}{3pt}
\caption{\textbf{Dataset splits and roles under LOSO.} $C\times I\times R$ denotes concepts, images per concept, and repetitions in each subject's processed splits. Responses are averaged per image. Calibration uses $c$ concepts from the new subject's training set; queries and gallery use the original test images, whose concepts are excluded from processed training.}
\label{tab:data}
\begin{tabular*}{\linewidth}{@{\extracolsep{\fill}}lcc@{}}
\toprule
&THINGS-EEG2&THINGS-MEG\\
\midrule
Subjects / channels&10 / 63&4 / 271\\
\midrule
\multicolumn{3}{c}{\textit{Per-subject processed splits}}\\
\midrule
Train ($C\times I\times R$)&$1{,}654\times10\times4$&$1{,}654\times12\times1$\\
Test ($C\times I\times R$)&$200\times1\times80$&$200\times1\times12$\\
\midrule
\multicolumn{3}{c}{\textit{LOSO: source training and target deployment}}\\
\midrule
Source training pairs&$9\times16{,}540$&$3\times19{,}848$\\
Target calibration pairs&$10c$&$12c$\\
Target test queries&200&200\\
Candidate images&200&200\\
\bottomrule
\end{tabular*}
\end{table}
% ---- tables/main_results ----
\begin{table*}[t]
\centering
\footnotesize
\setlength{\tabcolsep}{2.5pt}
\renewcommand{\arraystretch}{1.18}

\newlength{\MainTableContentWidth}
\setlength{\MainTableContentWidth}{\dimexpr\textwidth-16\tabcolsep\relax}
\newcommand{\MetricCell}[2]{%
  \makebox[2.3em][r]{$#1$}%
  \makebox[0.9em]{$\pm$}%
  \makebox[2.3em][r]{$#2$}%
}

\caption{\textbf{Label-free cross-subject retrieval under LOSO.}
Top-1/Top-5 (\%); our implementations report mean $\pm$ SD across three seeds.
Standard: source training without subject-specific rotations or the recovery auxiliary;
Direct: cosine retrieval without test-time calibration.}
\label{tab:main}

\begin{tabular}{
  >{\raggedleft\arraybackslash}p{.027\MainTableContentWidth}
  >{\raggedright\arraybackslash}p{.258\MainTableContentWidth}
  >{\raggedright\arraybackslash}p{.15\MainTableContentWidth}
  >{\raggedright\arraybackslash}p{.145\MainTableContentWidth}
  *{4}{>{\centering\arraybackslash}p{.105\MainTableContentWidth}}
}
\toprule
\multirow{2}{*}{\#}
& \multirow{2}{*}{Method}
& \multirow{2}{*}{Source training}
& \multirow{2}{*}{Deployment}
& \multicolumn{2}{c}{THINGS-EEG2}
& \multicolumn{2}{c}{THINGS-MEG} \\
\cmidrule(lr){5-6}\cmidrule(lr){7-8}
& & & & Top-1 & Top-5 & Top-1 & Top-5 \\
\midrule

\multicolumn{8}{c}{\textit{Published results}} \\
\midrule

1 & ATM-S~\cite{li2024visual} {\color{gray}\textit{NeurIPS'24}}
  & Standard & Direct
  & \multicolumn{1}{c}{11.8}
  & \multicolumn{1}{c}{33.7}
  & \multicolumn{1}{c}{--}
  & \multicolumn{1}{c}{--} \\

2 & UBP~\cite{wu2025ubp} {\color{gray}\textit{CVPR'25}}
  & Standard & Direct
  & \multicolumn{1}{c}{12.4}
  & \multicolumn{1}{c}{33.4}
  & \multicolumn{1}{c}{2.2}
  & \multicolumn{1}{c}{10.4} \\

3 & DTHA~\cite{wu2026dtha} {\color{gray}\textit{arXiv'26}}
  & Standard & Direct
  & \multicolumn{1}{c}{25.6}
  & \multicolumn{1}{c}{55.0}
  & \multicolumn{1}{c}{5.6}
  & \multicolumn{1}{c}{19.0} \\

4 & SAMGA~\cite{jiang2026samga} {\color{gray}\textit{arXiv'26}}
  & Subject-aware & Direct
  & \multicolumn{1}{c}{34.4}
  & \multicolumn{1}{c}{64.8}
  & \multicolumn{1}{c}{6.1}
  & \multicolumn{1}{c}{16.6} \\

5 & SATTC~\cite{huang2026sattc} {\color{gray}\textit{CVPR'26}}
  & Standard & SATTC
  & \multicolumn{1}{c}{14.8}
  & \multicolumn{1}{c}{38.4}
  & \multicolumn{1}{c}{--}
  & \multicolumn{1}{c}{--} \\

6 & SCORE~\cite{cui2026score} {\color{gray}\textit{arXiv'26}}
  & Recovery-aware & Coord. recovery
  & \multicolumn{1}{c}{53.23}
  & \multicolumn{1}{c}{83.55}
  & \multicolumn{1}{c}{--}
  & \multicolumn{1}{c}{--} \\

\midrule
\multicolumn{8}{c}{\textit{Our implementations with the adapted DTHA backbone}} \\
\midrule

7 & Standard & Standard & Direct
  & \MetricCell{22.20}{0.22}
  & \MetricCell{50.77}{0.60}
  & \MetricCell{4.83}{0.26}
  & \MetricCell{17.87}{0.57} \\

8 & SATTC & Standard & SATTC
  & \MetricCell{37.22}{1.91}
  & \MetricCell{67.23}{0.64}
  & \MetricCell{5.25}{0.25}
  & \MetricCell{18.12}{0.70} \\

9 & SCORE & Recovery-aware & Coord. recovery
  & \MetricCell{51.78}{0.95}
  & \MetricCell{82.50}{0.61}
  & \MetricCell{10.17}{0.89}
  & \MetricCell{\text{\bfseries 28.71}}{\text{\bfseries 1.26}} \\

\rowcolor{gray!10}
10 & Standard + PSA & Standard & PSA
   & \MetricCell{61.38}{0.49}
   & \MetricCell{85.37}{0.58}
   & \MetricCell{\text{\bfseries 11.29}}{\text{\bfseries 0.26}}
   & \MetricCell{28.21}{1.88} \\

\rowcolor{gray!10}
11 & Recovery-aware + PSA & Recovery-aware & PSA
   & \MetricCell{63.90}{1.48}
   & \MetricCell{86.80}{0.70}
   & \MetricCell{11.12}{0.43}
   & \MetricCell{27.25}{0.54} \\

\rowcolor{gray!10}
12 & CARL only & Calibration-aware & Direct
   & \MetricCell{21.37}{0.61}
   & \MetricCell{48.70}{1.18}
   & \MetricCell{3.88}{1.21}
   & \MetricCell{14.46}{0.56} \\

\rowcolor{green!10}
13 & CARL + PSA (ours) & Calibration-aware & PSA
   & \MetricCell{\text{\bfseries 71.72}}{\text{\bfseries 0.31}}
   & \MetricCell{\text{\bfseries 89.78}}{\text{\bfseries 0.41}}
   & \MetricCell{8.54}{1.32}
   & \MetricCell{24.42}{1.02} \\

\bottomrule
\end{tabular}
\end{table*}

\paragraph{Backbone implementation.}
We adapt the Dual-Teacher Hierarchical Alignment (DTHA) framework~\cite{wu2026dtha} as the common backbone for our main cross-subject retrieval comparisons. Its visual teachers, CLIP~\cite{radford2021clip} and DINOv2~\cite{oquab2024dinov2}, are indexed by $b$. Our implementation pairs each teacher with a separate EEG encoder shared across subjects. CARL adds subject-specific rotations in each feature space. We apply Eq.~\eqref{eq:mp} to each teacher's logits and their fixed equal-weight average, $C^{\rm fused}=\tfrac12(C^{\rm CLIP}+C^{\rm DINOv2})$:
\begin{equation}
\mathcal L_{\rm align}=\sum_b\mathcal L_{\rm MP}^b+\alpha\mathcal L_{\rm MP}^{\rm fused},
\qquad\alpha=0.25.
\label{eq:sourceloss}
\end{equation}
CARL uses this objective for both source training and target rotation learning. PSA shares correspondence weights across the two feature spaces and fits a separate map in each; final retrieval averages their CSLS scores.

\paragraph{Training and evaluation.}
Source training runs for 250 epochs, and the final checkpoints are evaluated. PSA uses eight rounds. Unless stated otherwise, we first average Top-1 and Top-5 accuracy over all ten EEG or four MEG LOSO folds for each seed, then report the mean and sample SD of these averages across three seeds. Table~\ref{tab:main} separates published results from our implementations using the same adapted DTHA backbone. Detailed hyperparameters and implementation settings are provided in Sec.~\ref{supp:implementation} of the supplementary material.

\subsection{Results under label-free deployment}\label{sec:label_free}
Table~\ref{tab:main} reports label-free retrieval.

\paragraph{THINGS-EEG2.}
CARL + PSA (\#13) achieves 71.72\% Top-1 and 89.78\% Top-5, the best results among the compared methods, exceeding SCORE's published results (\#6) by 18.49 and 6.23 percentage points, respectively. Across subjects, Top-1 is $71.72\pm14.35$\% (mean $\pm$ SD after averaging three seeds per subject); detailed results are provided in Sec.~\ref{supp:ablations} of the supplementary material.

The controlled comparisons distinguish the contributions of PSA and calibration-aware source training (CARL). With Standard source training, PSA improves Top-1 from 22.20\% to 61.38\% (\#7 vs.\ \#10), compared with 37.22\% for SATTC (\#8) and 50.40\% for SCORE's coordinate recovery (Sec.~\ref{supp:ablations} of the supplementary material). With Recovery-aware source training, replacing coordinate recovery with PSA improves Top-1 from 51.78\% to 63.90\% (\#9 vs.\ \#11). \textbf{PSA therefore improves retrieval under both source-training strategies.}

Holding PSA fixed, CARL outperforms Standard and Recovery-aware source training by 10.33 and 7.82 percentage points, respectively (\#13 vs.\ \#10 and \#11). Without test-time calibration, however, CARL does not improve direct retrieval: 21.37\% versus 22.20\% (\#12 vs.\ \#7). CARL aligns features after subject-specific rotation during source training, so encoder outputs need not directly align with image features. Subsequent calibration addresses the remaining orientation mismatch. \textbf{These results support CARL's intended role in learning representations for subsequent calibration.}

\paragraph{THINGS-MEG.}
\textbf{CARL's label-free gains on EEG do not extend to THINGS-MEG.} CARL + PSA (\#13) reaches 8.54\% Top-1, below Standard + PSA (11.29\%, \#10) and Recovery-aware + PSA (11.12\%, \#11). Diagnostics show that source rotations still improve discrimination, consistent with CARL's mechanism. However, source retrieval depends strongly on these rotations, while new-subject encoder outputs provide weak initial correspondences for PSA. This suggests that substantial subject-specific misalignment limits label-free transfer despite the benefit of source rotations. Detailed analyses are provided in Sec.~\ref{supp:meg}.

\subsection{Results under calibration-assisted deployment}\label{sec:assisted}
\begin{figure}[t]
\centering\includegraphics[width=\linewidth]{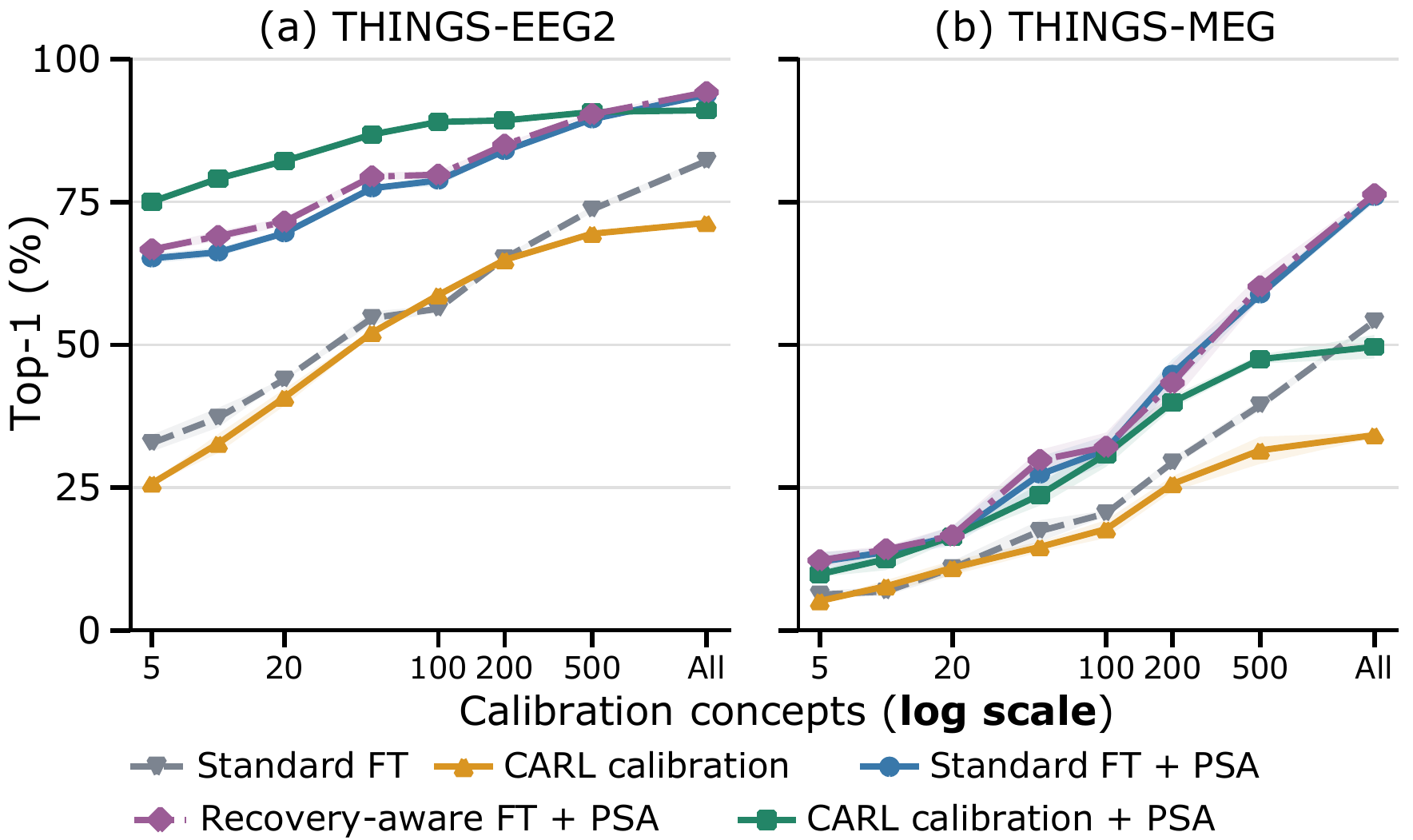}
\caption{\textbf{Cross-subject retrieval across calibration budgets.} Mean Top-1 over three seeds for different adaptation settings. The horizontal axis uses a logarithmic scale; ``All'' denotes all 1,654 calibration concepts.}
\label{fig:budget}
\end{figure}

Figure~\ref{fig:budget} compares CARL calibration with fine-tuning (FT) of EEG encoders from Standard and Recovery-aware source training, denoted Standard FT and Recovery-aware FT. CARL learns only target-specific rotations with the feature extractors frozen, whereas the FT baselines update the full EEG encoders. All methods use the same calibration sets at each budget. Training details are provided in Sec.~\ref{supp:implementation} of the supplementary material.

\paragraph{THINGS-EEG2.}

As shown in Fig.~\ref{fig:budget}(a), CARL calibration + PSA outperforms both Standard FT + PSA and Recovery-aware FT + PSA when calibration data are limited. With 200 calibration concepts (2,000 pairs), it uses only 12.1\% of the available target training data and achieves 89.27\% Top-1, approaching DTHA's reported 92.4\% within-subject result~\cite{wu2026dtha} and exceeding Standard FT + PSA by 5.33 percentage points. These results demonstrate CARL's effectiveness for cross-subject generalization with limited paired calibration data, although its advantage narrows as more data become available. Adding PSA substantially improves retrieval after paired calibration, showing that it provides further alignment benefits beyond the learned target rotations.

To isolate the contribution of source training, we also compare Standard and CARL with frozen encoders, the same target-rotation learner, and PSA. CARL still achieves higher retrieval accuracy under this matched comparison, supporting the benefit of calibration-aware source training beyond the choice of target adaptation. We further find that CARL representations can be effectively calibrated using either closed-form orthogonal fitting or learned target rotations before PSA, demonstrating compatibility with both calibration procedures. Detailed comparisons are provided in Sec.~\ref{supp:ablations}.

\paragraph{THINGS-MEG.}
Under calibration-assisted deployment, CARL calibration + PSA still falls behind encoder fine-tuning at larger calibration budgets (Fig.~\ref{fig:budget}(b)), consistent with the transfer limitations discussed in Sec.~\ref{sec:label_free}.

\subsection{CARL design and representation analysis}
\paragraph{Rotation constraint.}
We compare subject-specific rotations with unrestricted $d\times d$ linear maps. Both use identity initialization and source-subject centering, with the remaining settings unchanged. Rotations perform better at all three budgets (Table~\ref{tab:rotation_design}(a)), suggesting that orientation adjustment can effectively model subject-specific differences. This supports our choice of the rotation constraint in CARL.
% ---- tables/rotation_design ----
\begin{table}[t]
\centering\footnotesize\setlength{\tabcolsep}{2pt}
\caption{\textbf{Rotation constraint and placement.} THINGS-EEG2 Top-1 (\%). Source training omits the recovery auxiliary. All variants use PSA, preceded by a learned target output rotation when calibration pairs are available.}
\label{tab:rotation_design}
\label{tab:rotation_constraint}
\label{tab:rotation_placement}
\begin{tabular*}{\linewidth}{@{\extracolsep{\fill}}lccc@{}}
\toprule
& \multicolumn{3}{c}{Target calibration pairs}\\
\cmidrule(l){2-4}
Source design & 0 & 200 & 2,000\\
\midrule
\multicolumn{4}{l}{\textit{(a) Output-map constraint}}\\
Unrestricted linear & $65.30\pm0.61$ & $69.58\pm0.23$ & $76.97\pm0.45$\\
Rotation (CARL) & \textbf{71.72\,$\pm$\,0.31} & \textbf{82.15\,$\pm$\,0.18} & \textbf{89.27\,$\pm$\,0.50}\\
\midrule
\multicolumn{4}{l}{\textit{(b) Rotation placement}}\\
Input channels & $51.72\pm2.20$ & $52.40\pm2.61$ & $59.07\pm1.38$\\
Input + output & $67.38\pm3.15$ & $77.07\pm1.24$ & $84.95\pm0.26$\\
Output (CARL) & \textbf{71.72\,$\pm$\,0.31} & \textbf{82.15\,$\pm$\,0.18} & \textbf{89.27\,$\pm$\,0.50}\\
\bottomrule
\end{tabular*}
\end{table}

\paragraph{Rotation placement.}
We next examine where to model subject-specific orientation differences. Output-only rotations outperform input-channel rotations and their combination (Table~\ref{tab:rotation_design}(b)). Output rotations act directly in the space used for image alignment and target calibration, whereas input rotations pass through a nonlinear encoder and need not produce an output-space rotation.

\begin{figure}[!t]
\centering\includegraphics[width=\linewidth]{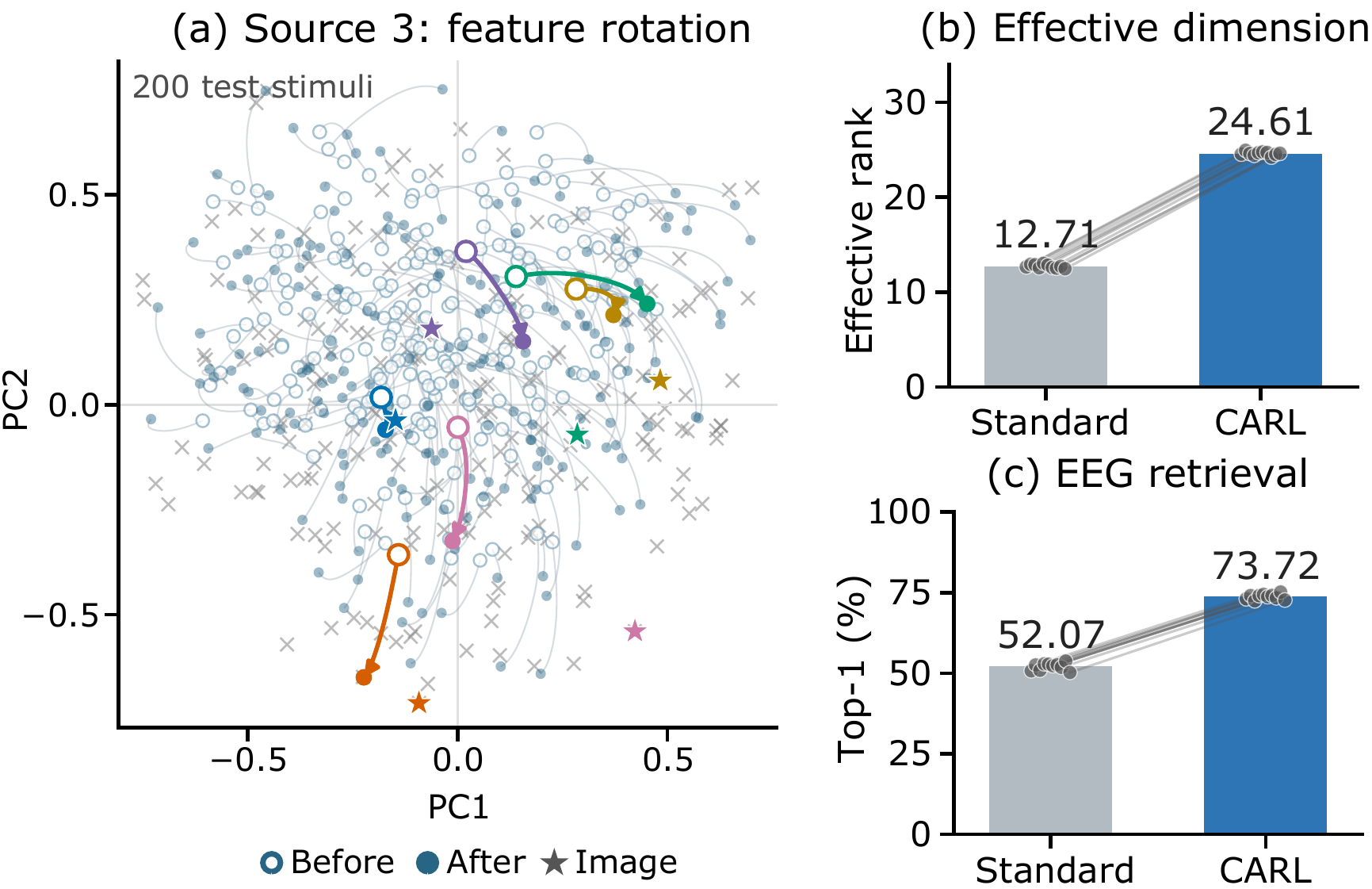}
\caption{\textbf{Evidence for CARL's alignment mechanism.} Source-subject diagnostics without target calibration or PSA. (a) EEG rotation paths projected onto the first two principal components of image embeddings; six randomly sampled stimuli are highlighted. (b) Effective dimension of encoder outputs. (c) Same-stimulus EEG retrieval across source subjects using CARL's learned source rotations. Bars show overall means; connected dots show fold means over three seeds.}
\label{fig:mechanism}
\end{figure}

\paragraph{Analysis of CARL's mechanism.}
Having evaluated CARL's effectiveness in Secs.~\ref{sec:label_free} and~\ref{sec:assisted}, we now examine how it divides the alignment tasks. Figure~\ref{fig:mechanism}(a) visualizes the effect of the learned subject-specific rotations in a shared PCA space. The trajectories illustrate how rotation can bring EEG representations closer to their matching image features. On the source subjects' test splits, CARL with these rotations improves EEG-to-image Top-1 from 70.18\% to 84.26\%, a gain of 14.08 percentage points over Standard. This supports CARL's rationale of reducing competing demands on the shared encoder by assigning orientation adjustment to subject-specific rotations.

We further examine the representations produced by the shared EEG encoder. CARL increases their effective dimension from 12.71 to 24.61 (Fig.~\ref{fig:mechanism}(b)), indicating less concentrated feature variance. With the learned source rotations, same-stimulus EEG retrieval across source subjects also improves from 52.07\% to 73.72\% (Fig.~\ref{fig:mechanism}(c)). These results suggest that CARL learns discriminative information that can be used more effectively after orientation alignment, providing a basis for subsequent calibration. As Sec.~\ref{sec:label_free} shows, this does not guarantee better direct retrieval from unaligned encoder outputs.

\paragraph{Generality across encoders.}
Source rotations consistently improve retrieval across seven alternative EEG encoders under matched comparisons (Sec.~\ref{supp:ablations}).

\subsection{Analysis of PSA}
We examine how PSA's components and iterative refinement contribute to retrieval, and then evaluate its extension to larger candidate galleries.

\paragraph{Component analysis.}
Table~\ref{tab:psa} compares full PSA (\#1) with variants that change one component at a time, keeping CARL's EEG encoders fixed. With paired calibration, all variants reuse the same learned target rotations. To examine the role of soft correspondence, we replace it with a hard one-to-one assignment at each round (\#4), retaining both row and column constraints. Comparing \#1 and \#4 shows that soft correspondence improves retrieval without paired data and with 200 calibration pairs, supporting the use of multiple candidate matches when initial alignment is uncertain. Comparisons with independent correspondence (\#3) and no column balance (\#5) further show the benefits of combining teacher evidence and coordinating candidate matches. Moment matching (\#6) provides smaller gains.
% ---- tables/psa_components ----
\begin{table}[t]
\centering\small\setlength{\tabcolsep}{3pt}
\caption{\textbf{PSA component ablations.} Top-1 (\%) on THINGS-EEG2, averaged over ten subjects and three seeds. Temperature-schedule controls ($\eta_k$) and full statistics are in Sec.~\ref{supp:ablations}.}
\label{tab:psa}
\begin{tabular*}{\linewidth}{@{\extracolsep{\fill}}rlrrr@{}}
\toprule
\# & Variant & No pairs & 200 pairs & 2,000 pairs\\
\midrule
\textbf{1} & \textbf{Full PSA} & \textbf{71.72} & \textbf{82.15} & \textbf{89.27}\\
2 & One round & 56.78 & 73.42 & 87.17\\
3 & Independent correspondence & 65.12 & 74.05 & 82.57\\
4 & Hard one-to-one matching & 57.78 & 74.08 & 91.55\\
5 & No column balance & 58.17 & 68.53 & 77.82\\
6 & No moment matching & 70.72 & 80.67 & 88.17\\
\bottomrule
\end{tabular*}
\end{table}

\paragraph{Progressive refinement.}
Full PSA (\#1) outperforms the one-round variant (\#2) at all three calibration budgets. In label-free EEG retrieval, the proportion of queries whose highest-weight candidate is correct increases from 48.15\% to 71.48\% between the first and eighth rounds, while the mean weight on the true image rises from 35.91\% to 71.01\%. These changes indicate that repeated alignment improves the correspondence estimates used for subsequent fitting. The updates use inferred correspondence weights, without ground-truth test matches or retrieval accuracy as supervision. We use eight rounds for all main results because EEG retrieval gains largely level off around this point (Fig.~\ref{fig:eegiterations}).

\paragraph{Expanded galleries.}
To assess PSA in a broader retrieval setting, we expand the gallery from 200 to 1,854 images while keeping 200 EEG queries. We adapt PSA with a capacity constraint that allows additional candidates to remain unmatched. This extension outperforms SCORE's coordinate recovery on identical features under label-free deployment. Detailed comparisons across gallery sizes and calibration budgets are provided in Sec.~\ref{supp:deployment_scope}.

\subsection{Qualitative retrieval results}
\begin{figure}[t]
\centering\includegraphics[width=\linewidth]{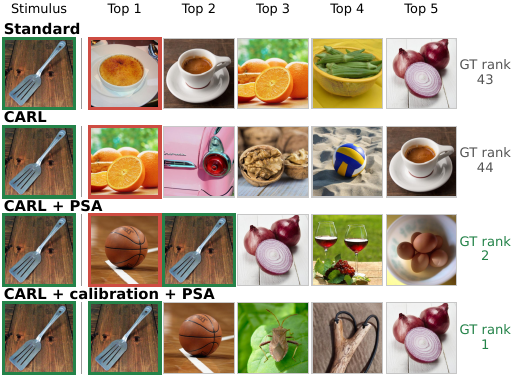}
\caption{\textbf{Retrieval before and after calibration.} Top-5 images for one held-out EEG query. The final row uses 2,000 calibration pairs. Green borders mark the true image; red borders mark an incorrect Top-1 result. The right column gives the true image's rank in the full gallery.}
\label{fig:retrieval}
\end{figure}

Figure~\ref{fig:retrieval} compares retrieval results for the same EEG query under different source-training and calibration settings. With CARL alone, the correct image ranks 44th; its rank improves to 2nd after PSA and to 1st when paired calibration is followed by PSA. This example illustrates how subsequent calibration improves retrieval from CARL representations. Additional examples and analyses are provided in Sec.~\ref{supp:deployment_scope}.
% ---- sections/05_conclusion ----
\begin{samepage}
\section{Conclusion}
To improve cross-subject generalization in practical EEG-to-image retrieval, we proposed CARL to learn representations that are easier to calibrate for new subjects. By assigning subject-specific orientation adjustment to learnable rotations, CARL allows the shared encoder to focus on stimulus-related alignment. We introduced PSA to refine alignment with or without paired calibration data. Experiments on THINGS-EEG2 show improved retrieval, especially with limited calibration data, while representation analyses support CARL's mechanism. These findings offer a new perspective on cross-subject neural decoding through representation learning designed for subsequent calibration.
\par\end{samepage}
\clearpage
\ifdefined\XeTeXversion\linespread{1}\selectfont\fi
\pdfbookmark[1]{LLM Usage Statement}{llm-note}
\section*{LLM Usage Statement}
OpenAI Codex and AI assistance accessed through Cursor were used for research ideation, experimental software development and debugging, result aggregation, literature checking, and drafting and revising text. No generative images were used as experimental evidence. Responsibility for the experimental record, citations, scientific interpretation, and final submitted content remains with the human authors.
\pdfbookmark[1]{References}{references}

% ---- Supplementary Material ----
\clearpage
\setcounter{section}{0}
\setcounter{subsection}{0}
\setcounter{subsubsection}{0}
\setcounter{table}{0}
\setcounter{figure}{0}
\setcounter{equation}{0}
\renewcommand{\thesection}{S\arabic{section}}
\renewcommand{\thetable}{S\arabic{table}}
\renewcommand{\thefigure}{S\arabic{figure}}
\renewcommand{\theequation}{S\arabic{equation}}
\renewcommand{\theHsection}{supp.\arabic{section}}
\renewcommand{\theHsubsection}{\theHsection.\arabic{subsection}}
\renewcommand{\theHsubsubsection}{\theHsubsection.\arabic{subsubsection}}
\renewcommand{\theHtable}{supp.\arabic{table}}
\renewcommand{\theHfigure}{supp.\arabic{figure}}
\renewcommand{\theHequation}{supp.\arabic{equation}}
\ifdefined\pdftexversion
  \microtypesetup{expansion=false}
\fi
\CARLSupplementTitle
\pdfbookmark[0]{Supplementary Material}{supplement}
\section{Experimental setup and implementation}\label{supp:implementation}
The main paper outlines the experimental setup. Here we provide further details on data preprocessing, training, and PSA implementation.

\subsection{Data preprocessing and calibration sets}\label{supp:data_source}
\paragraph{Preprocessing.}
We follow the DTHA preprocessing pipeline~\cite{supp-wu2026dtha} and use responses recorded during the first second after stimulus onset. THINGS-EEG2 inputs contain 63 channels and 250 time samples at 250 Hz. THINGS-MEG inputs contain 271 channels and 201 time samples at 200 Hz.

\paragraph{Calibration set construction.}
We construct nested calibration sets using a fixed random order of concepts, so each smaller set is contained in the larger ones. The THINGS-EEG2 and THINGS-MEG calibration budgets are listed in Sec.~\ref{sec:data_protocol} of the main paper.

\subsection{Training details}\label{supp:calibration}\label{supp:statistics}
\paragraph{Environment.}
Our implementation is based on Python 3.12.7, PyTorch 2.4.0, and CUDA 12.1. Experiments are conducted on a server equipped with Intel Xeon Gold 6330 processors, 256 GB of system memory, and 8 NVIDIA GeForce RTX 3090 GPUs.
\par\vspace{\baselineskip}% Keep the original S1 column break.

\paragraph{Source training.}
We follow DTHA's basic optimization settings~\cite{supp-wu2026dtha}: AdamW with learning rate $10^{-3}$, weight decay $10^{-4}$, 10 warmup epochs, and cosine learning-rate decay. Source-training comparisons share these settings. We train for 250 epochs with a gradient-clipping threshold of 5 and evaluate the final checkpoint. Each epoch covers all training pairs from the 9 THINGS-EEG2 source subjects (3 for THINGS-MEG) in the LOSO fold. We freeze the visual backbones and train the EEG encoders and visual fusion and projection modules. The EEG and image outputs are 1,024-dimensional in each feature space. We set the contrastive temperature to 0.07 and use DTHA's fused-loss weight of 0.25. We use seeds 2025, 2026, and 2027 for THINGS-EEG2 and 42, 1234, and 2025 for THINGS-MEG. Standard, CARL, and unrestricted-map controls share the same alignment loss.

\paragraph{Paired calibration and fine-tuning.}
We freeze the feature extractors and learn target rotations using AdamW with a learning rate of $10^{-3}$. Most encoder fine-tuning runs use the same learning rate. Standard FT and Recovery-aware FT update both EEG encoders while freezing visual modules and keeping batch-normalization statistics fixed. For both target rotation learning and encoder fine-tuning, we select the number of training epochs by 3-fold validation within the calibration set, keeping concepts disjoint across folds. We then refit using all calibration data. Closed-form paired calibration requires no iterative training; its definition and solution are given in Sec.~\ref{supp:closed_calibration}.

\subsection{PSA implementation}\label{supp:psa_settings}
\paragraph{PSA in the DTHA framework.}
For clarity, the main paper describes PSA in one EEG--image feature space. Our implementation of DTHA uses two visual teachers, CLIP and DINOv2, each paired with a separate EEG encoder. We index the corresponding EEG--image feature spaces by $b\in\{\mathrm{CLIP},\mathrm{DINOv2}\}$. We preprocess the features in each space independently. At round $k$, we average the two CSLS score matrices, $\overline S_k=\tfrac12(S_k^{\rm CLIP}+S_k^{\rm DINOv2})$, and use this average to estimate a shared correspondence matrix $P_k$. Using $P_k$, we fit a separate orthogonal map $O_k^b$ and update the EEG queries in each feature space. After the terminal refit, we average the two CSLS score matrices for final ranking.

\paragraph{PSA settings.}
All main experiments use 8 PSA rounds, a CSLS neighborhood size of 10, and 40 log-domain Sinkhorn iterations~\cite{supp-cuturi2013sinkhorn} per round. We set the correspondence temperature to $\eta_k=\max(0.05\cdot0.7^k,0.02)$, with the round index $k$ starting at 0. The coefficient of the identity penalty is $\lambda_k=\max(0.02\|Z_{0,c}^{\top}W_kG_c\|_2,10^{-8})$. After 8 rounds, we fix the final correspondence weights and refit the map with the identity-penalty coefficient reduced to $10^{-8}$, allowing greater orientation adjustment. We use this schedule in all main experiments. Section~\ref{supp:fitting} describes the updates, and Table~\ref{tab:eta_sensitivity} compares temperature schedules.

\section{PSA design and map fitting}\label{supp:fitting}\label{supp:soft_fit}
The main paper introduces the PSA procedure. Here we explain its motivation, the solution for the orthogonal map, the role of CSLS, and the rationale for the temperature schedule and iteration count.

\paragraph{Design motivation.}
For a new subject, EEG and image features may remain misaligned, so even high-confidence pseudo-matches can be incorrect. SCORE selects mutual nearest-neighbor EEG--image pairs as landmarks and fits one orthogonal map using confidence weights~\cite{supp-cui2026score}. Incorrect landmarks can bias the map applied to all queries, and a single fit cannot reassess these pairs using the updated features. Building on the joint estimation of correspondences and orthogonal maps in Wasserstein Procrustes~\cite{supp-grave2019wasserstein}, we propose Progressive Soft Alignment (PSA). PSA assigns weights to multiple candidate images for each query and re-estimates these weights after each alignment update. As alignment improves, correct candidates that initially received low weights can contribute more to subsequent map fitting. This allows PSA to revise its initial pseudo-matches as it refines the alignment.

\paragraph{Orthogonal map estimation.}
At each round, we use the soft correspondence weight matrix $P_k$ to estimate an orthogonal map from the initial EEG features to the image feature space. Each entry $(P_k)_{ij}$ weights the contribution of the query--image pair $(i,j)$ to the fit, so multiple candidates can contribute for each query. In each feature space, we use one map to align all EEG queries in the current batch. We minimize the weighted sum of squared distances between transformed EEG features and candidate image features, with an identity penalty to limit large orientation changes. The resulting regularized orthogonal Procrustes problem has a closed-form solution via singular value decomposition (SVD).

Let $W_k=P_k/n$. Its row sums $a=W_k\mathbf1$ and column sums $b=W_k^{\top}\mathbf1$ give the query and image weights, respectively. The weighted feature means are $\mu_{Z,k}=a^{\top}Z_0$ and $\mu_{G,k}=b^{\top}G$. We center the features as $Z_{0,c}=Z_0-\mathbf1\mu_{Z,k}$ and $G_c=G-\mathbf1\mu_{G,k}$. Under the constraint $O^{\top}O=I_d$, minimizing the objective is equivalent to maximizing the following trace:
\begin{equation}
\max_{O^{\top}O=I_d}\operatorname{tr}(O^{\top}M_k),\quad
M_k=Z_{0,c}^{\top}W_kG_c+\lambda_k I_d.
\end{equation}
If $M_k=U\Sigma V^{\top}$, the solution is $O_k=UV^{\top}$~\cite{supp-schonemann1966generalized}. To reduce computation, we perform the SVD only in the subspace spanned by the centered EEG and image feature vectors. The map acts as the identity on the orthogonal complement. Unlike the source and target rotations obtained by exponentiating skew-symmetric matrices, the PSA map is not required to have determinant $+1$.

At each round, we estimate $P_k$ from the current features $Z_k$ and refit the map from the fixed initial features $Z_0$. The previous update therefore influences the next map through $P_k$; the maps themselves are not multiplied across rounds.

\paragraph{CSLS for retrieval.}
Some image features are broadly similar to many EEG queries and repeatedly appear among their nearest neighbors, a phenomenon known as hubness. CSLS uses average neighborhood similarity to lower these candidates' scores, reducing their dominance in retrieval ranking~\cite{supp-conneau2018word}. In the main experiments, fixed row and column sums make the total CSLS neighborhood correction constant across all feasible correspondence matrices. This leaves the exact optimal correspondence weights unchanged. When column constraints are relaxed, CSLS can also affect the estimated correspondence weights.

\paragraph{Terminal refit.}
With the final correspondence weights fixed, we reduce the identity penalty and refit the map to allow greater orientation adjustment. This step estimates no new correspondences; Table~\ref{tab:fullcomponents} tests its contribution by omitting it.

\paragraph{Temperature schedule and iteration count.}\label{supp:progressive_refinement}
When initial alignment is poor, several candidates may be plausible for an EEG query. PSA therefore starts with a larger temperature $\eta_k$ to distribute weights across candidates, then gradually lowers it to allow the weights to concentrate in later rounds.

\begin{figure}[t]
\centering\includegraphics[width=\linewidth]{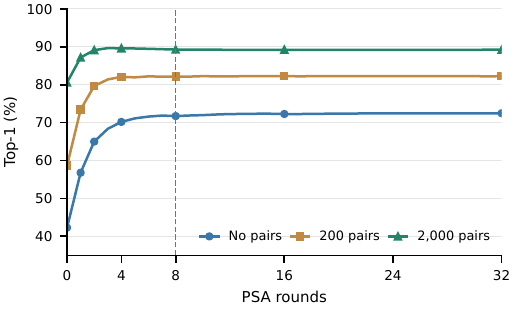}
\caption{\textbf{Progressive alignment on THINGS-EEG2.} Mean Top-1 over 10 subjects and 3 seeds. Round 0 shows retrieval after PSA initialization. For each paired-calibration setting, the learned target rotation remains fixed across PSA rounds. The dashed line marks the 8 rounds used in the main experiments.}
\label{fig:eegiterations}
\end{figure}

To assess whether the updates stabilize, we compute the root-mean-square change in normalized EEG query features between consecutive rounds and average it over the two feature spaces. On THINGS-EEG2, the mean displacement at round 8 is 96.7\%, 98.0\%, and 99.2\% smaller than at round 1 with 0, 200, and 2,000 calibration pairs, respectively. This reduction in update magnitude supports using 8 rounds across the main experiments. The retrieval curves in Fig.~\ref{fig:eegiterations} also show limited gains from further iterations.

\section{Source training and calibration comparisons}\label{supp:ablations}\label{supp:psa_components}
\begin{table*}[t]
\centering\footnotesize
\setlength{\tabcolsep}{3pt}\renewcommand{\arraystretch}{1.06}
\caption{\textbf{Comparing source-training strategies under each paired calibration procedure.} Top-1 (\%) is reported as the mean and sample SD across 3 seeds, after averaging the LOSO folds within each seed. Row \#1 uses no paired calibration data and is repeated as a reference for both budgets.}
\label{tab:target_controls}
\begin{tabular}{>{\centering\arraybackslash}p{\dimexpr.045\textwidth-2\tabcolsep\relax}>{\raggedright\arraybackslash}p{\dimexpr.18\textwidth-2\tabcolsep\relax}>{\raggedright\arraybackslash}p{\dimexpr.215\textwidth-2\tabcolsep\relax}*{4}{>{\raggedleft\arraybackslash}p{\dimexpr.14\textwidth-2\tabcolsep\relax}}}
\toprule
\multicolumn{7}{l}{\textit{THINGS-EEG2}}\\
\# & Source training & Paired calibration & \multicolumn{2}{c}{200 pairs} & \multicolumn{2}{c}{2,000 pairs}\\
\cmidrule(lr){4-5}\cmidrule(lr){6-7}
&&& Without PSA & With PSA & Without PSA & With PSA\\
\midrule
1 & Standard & None & $22.20\pm0.22$ & \cellcolor{gray!10}$61.38\pm0.49$ & $22.20\pm0.22$ & \cellcolor{gray!10}$61.38\pm0.49$\\
2 & Standard & Target rotation learning & $33.28\pm0.89$ & \cellcolor{gray!10}$63.30\pm0.30$ & $50.88\pm0.71$ & \cellcolor{gray!10}$68.68\pm0.85$\\
\rowcolor{gray!10}
\textbf{3} & \textbf{Calibration-aware} & \textbf{Target rotation learning} & $40.75\pm1.47$ & $\mathbf{82.15\pm0.18}$ & $\mathbf{64.83\pm0.42}$ & $\mathbf{89.27\pm0.50}$\\
4 & Standard & Closed-form fitting & $37.47\pm1.27$ & \cellcolor{gray!10}$63.58\pm0.60$ & $41.83\pm0.70$ & \cellcolor{gray!10}$66.83\pm0.96$\\
\rowcolor{gray!10}
5 & Calibration-aware & Closed-form fitting & $\mathbf{42.20\pm0.25}$ & $81.68\pm0.63$ & $58.38\pm0.58$ & $85.63\pm0.50$\\
\midrule
\multicolumn{7}{l}{\textit{THINGS-MEG}}\\
\# & Source training & Paired calibration & \multicolumn{2}{c}{240 pairs} & \multicolumn{2}{c}{2,400 pairs}\\
\cmidrule(lr){4-5}\cmidrule(lr){6-7}
&&& Without PSA & With PSA & Without PSA & With PSA\\
\midrule
1 & Standard & None & $4.83\pm0.26$ & \cellcolor{gray!10}$11.29\pm0.26$ & $4.83\pm0.26$ & \cellcolor{gray!10}$11.29\pm0.26$\\
2 & Standard & Target rotation learning & $8.08\pm1.16$ & \cellcolor{gray!10}$14.46\pm1.65$ & $17.63\pm0.98$ & \cellcolor{gray!10}$27.00\pm1.56$\\
\rowcolor{gray!10}
\textbf{3} & \textbf{Calibration-aware} & \textbf{Target rotation learning} & $\mathbf{10.92\pm1.28}$ & $\mathbf{16.42\pm0.64}$ & $\mathbf{25.63\pm1.31}$ & $\mathbf{39.92\pm1.08}$\\
4 & Standard & Closed-form fitting & $7.63\pm0.63$ & \cellcolor{gray!10}$14.17\pm1.91$ & $10.71\pm0.26$ & \cellcolor{gray!10}$21.58\pm0.80$\\
\rowcolor{gray!10}
5 & Calibration-aware & Closed-form fitting & $10.71\pm1.09$ & $16.29\pm0.51$ & $22.29\pm0.14$ & $33.96\pm0.73$\\
\bottomrule
\end{tabular}
\end{table*}
The main paper reports retrieval performance with CARL and PSA under both deployment settings. We first introduce closed-form paired calibration, then compare source-training strategies while holding the calibration or deployment procedure fixed. We next evaluate CARL with other EEG encoders and on Alljoined-1.6M, and examine performance differences across target subjects. We also report additional statistics for the PSA component ablations.

\subsection{Closed-form paired calibration}\label{supp:closed_calibration}
In calibration-assisted deployment, CARL keeps the feature extractors frozen and learns a rotation for the target subject through contrastive training on paired EEG--image data. We also consider closed-form fitting, which directly estimates an orthogonal transformation matrix for the target subject from known EEG--image pairs. In each feature space, we normalize the paired EEG and image feature vectors, center the two sets separately, and fit an orthogonal map with identity regularization using SVD. For each normalized test EEG feature, we subtract the mean EEG feature of the calibration set, apply the map, and add the mean image feature of that set. PSA can then further align these features with the candidate image features.

\subsection{Comparing source-training strategies}\label{supp:matched_controls}
\paragraph{Calibration-assisted deployment.}
For each paired calibration procedure, Table~\ref{tab:target_controls} compares source-training strategies with frozen feature extractors and identical calibration pairs. The baseline uses Standard source training and no paired calibration (\#1). Learning a target rotation improves retrieval accuracy at both calibration budgets, whether or not PSA is applied (\#2 vs.\ \#1).

Calibration-aware source training outperforms Standard under both target rotation learning (\#3 vs.\ \#2) and closed-form fitting (\#5 vs.\ \#4) on EEG and MEG. \textbf{Both paired calibration procedures are effective within CARL and benefit from calibration-aware source training.} Within CARL, target rotation learning generally achieves higher retrieval accuracy than closed-form fitting (\#3 vs.\ \#5); the only exception is EEG with 200 calibration pairs without PSA.

\paragraph{Label-free deployment.}
Table~\ref{tab:deployment_controls} extends Table~\ref{tab:main} of the main paper to all 9 combinations of 3 source-training strategies and 3 deployment methods. We compare deployment methods using identical features, and source-training strategies using the same deployment method. These comparisons distinguish the contributions of source training and test-time calibration. \textbf{The EEG results show that PSA improves retrieval across source-training strategies and that calibration-aware source training provides further gains when combined with PSA.} Section~\ref{supp:meg} examines why CARL + PSA underperforms Standard + PSA on MEG.
\begin{table}[t]
\centering\footnotesize
\setlength{\tabcolsep}{2.5pt}\renewcommand{\arraystretch}{1.08}
\caption{\textbf{Source training and label-free deployment.} Top-1 (\%); subscripts give the sample SD across 3 seeds, with LOSO folds averaged within each seed. For each source-training strategy, all deployment methods use the same features. Direct ranks images by cosine similarity; Coord. recovery applies SCORE's coordinate recovery strategy.}
\label{tab:deployment_controls}
\begin{tabular}{@{}p{.29\linewidth}p{.27\linewidth}>{\raggedleft\arraybackslash}p{\dimexpr.22\linewidth-3\tabcolsep\relax}>{\raggedleft\arraybackslash}p{\dimexpr.22\linewidth-3\tabcolsep\relax}@{}}
\toprule
Source training & Deployment & EEG & MEG\\
\midrule
Standard & Direct & $22.20_{\pm0.22}$ & $4.83_{\pm0.26}$\\
Standard & Coord. recovery & $50.40_{\pm0.62}$ & $10.04_{\pm0.52}$\\
\rowcolor{gray!10}
Standard & PSA & $61.38_{\pm0.49}$ & $11.29_{\pm0.26}$\\
\midrule
Recovery-aware & Direct & $22.58_{\pm0.63}$ & $5.08_{\pm0.19}$\\
Recovery-aware & Coord. recovery & $51.78_{\pm0.95}$ & $10.17_{\pm0.89}$\\
\rowcolor{gray!10}
Recovery-aware & PSA & $63.90_{\pm1.48}$ & $11.12_{\pm0.43}$\\
\midrule
\rowcolor{gray!10}
Calibration-aware & Direct & $21.37_{\pm0.61}$ & $3.88_{\pm1.21}$\\
\rowcolor{gray!10}
Calibration-aware & Coord. recovery & $50.40_{\pm0.57}$ & $8.00_{\pm1.23}$\\
\rowcolor{gray!10}
Calibration-aware & PSA & $71.72_{\pm0.31}$ & $8.54_{\pm1.32}$\\
\bottomrule
\end{tabular}
\end{table}

\subsection{Generality across EEG encoders}\label{supp:encoders}
We replace DTHA's default EEG encoder, AMSPBE~\cite{supp-wu2026dtha}, with seven alternative architectures and compare Standard with calibration-aware source training for each. At each calibration budget, the two source-training strategies use the same deployment procedure (Table~\ref{tab:encoder_generality}).
\begin{table}[t]
\centering\footnotesize\setlength{\tabcolsep}{2pt}
\caption{\textbf{Generality of CARL across EEG encoders.} THINGS-EEG2 Top-1 (\%), averaged over 10 LOSO folds (seed 2026). Shading marks the default DTHA encoder.}
\label{tab:encoder_generality}
\begin{tabular}{p{\dimexpr.40\linewidth-2\tabcolsep\relax}*{4}{>{\centering\arraybackslash}p{\dimexpr.15\linewidth-2\tabcolsep\relax}}}
\toprule
& \multicolumn{2}{c}{0 pairs} & \multicolumn{2}{c}{200 pairs} \\
\cmidrule(lr){2-3}\cmidrule(lr){4-5}
Encoder & \shortstack{Standard\\+ PSA} & \shortstack{CARL\\+ PSA} & \shortstack{Standard\\+ PSA} & \shortstack{CARL\\+ PSA}\\
\midrule
\rowcolor{gray!10}
AMSPBE {\scriptsize\itshape\hypersetup{citecolor=gray}\textcolor{gray}{DTHA~\cite{supp-wu2026dtha}}} & 61.80 & \textbf{72.05} & 63.50 & \textbf{81.95}\\
SpatialConv {\scriptsize\itshape\hypersetup{citecolor=gray}\textcolor{gray}{LVBP~\cite{supp-liu2026visualeeg}}} & 61.15 & \textbf{71.05} & 63.10 & \textbf{81.40}\\
STAE {\scriptsize\itshape\hypersetup{citecolor=gray}\textcolor{gray}{ATS~\cite{supp-wu2026ats}}} & 50.25 & \textbf{59.40} & 50.75 & \textbf{70.35}\\
EEGProject {\scriptsize\itshape\hypersetup{citecolor=gray}\textcolor{gray}{UBP~\cite{supp-wu2025ubp}}} & 13.40 & \textbf{18.70} & 14.75 & \textbf{17.85}\\
TSConv {\scriptsize\itshape\hypersetup{citecolor=gray}\textcolor{gray}{NICE~\cite{supp-song2024nice}}} & 33.85 & \textbf{51.20} & 36.75 & \textbf{56.00}\\
EEGNet {\scriptsize\itshape\hypersetup{citecolor=gray}\textcolor{gray}{JNE'18~\cite{supp-lawhern2018eegnet}}} & 43.50 & \textbf{52.75} & 49.10 & \textbf{58.40}\\
ShallowNet {\scriptsize\itshape\hypersetup{citecolor=gray}\textcolor{gray}{HBM'17~\cite{supp-schirrmeister2017deep}}} & 35.45 & \textbf{49.30} & 35.70 & \textbf{56.50}\\
DeepConvNet {\scriptsize\itshape\hypersetup{citecolor=gray}\textcolor{gray}{HBM'17~\cite{supp-schirrmeister2017deep}}} & 40.45 & \textbf{46.85} & 41.55 & \textbf{53.00}\\
\bottomrule
\end{tabular}
\end{table}

Across all seven alternative encoders, CARL achieves higher mean Top-1 accuracy than Standard. Gains range from 5.30 to 17.35 percentage points without calibration pairs and from 3.10 to 20.80 points with 200 pairs.

\subsection{Evaluation on Alljoined-1.6M}\label{supp:alljoined}
\paragraph{Dataset and setup.}
We further evaluate CARL on Alljoined-1.6M~\cite{supp-xu2025alljoined}, which contains EEG recordings from 20 participants collected with a 32-channel consumer-grade system. The visual stimuli are the same as in THINGS-EEG2, but the participants and recording hardware differ. We use the released preprocessed data and average EEG responses across repetitions of each image within each subject. Each response contains 250 time points covering the first second after stimulus onset. The training and test splits contain 16,540 and 200 images, respectively, from disjoint concepts.

We train and evaluate the models under 20-fold LOSO with seed 2026, using the DTHA framework adapted to the 32-channel input. Calibration sets contain 200, 2,000, or 5,000 EEG--image pairs drawn from the target subject's training split, with smaller sets included in larger ones. In calibration-assisted deployment, CARL keeps the feature extractors frozen and learns a target-subject rotation through contrastive training. Standard FT and Recovery-aware FT fine-tune the EEG encoders without learning target rotations, while keeping the visual modules fixed. All three methods use the same calibration pairs and apply PSA afterward. We retain the PSA configuration used on THINGS-EEG2 without retuning it for Alljoined.
\begin{table}[t]
\centering\footnotesize
\setlength{\tabcolsep}{2pt}\renewcommand{\arraystretch}{1.08}
\caption{\textbf{Alljoined-1.6M retrieval across calibration budgets.} Our implementations report mean Top-1 (\%) over 20 LOSO folds (seed 2026). Published SCORE uses SAMGA and 3 seeds. SCORE-style combines Recovery-aware training with coordinate recovery. No FT or target rotation learning is used at 0 pairs.}
\label{tab:alljoined}
\begin{tabular}{>{\raggedright\arraybackslash}p{\dimexpr.44\linewidth-2\tabcolsep\relax}*{4}{>{\centering\arraybackslash}p{\dimexpr.14\linewidth-2\tabcolsep\relax}}}
\toprule
Method & \multicolumn{4}{c}{Calibration pairs}\\
\cmidrule(lr){2-5}
& 0 & 200 & 2,000 & 5,000\\
\midrule
SCORE Published & 12.01 & -- & -- & --\\
\midrule
\multicolumn{5}{l}{\textit{Our implementations (DTHA)}}\\
SCORE-style & 15.65 & -- & -- & --\\
\rowcolor{gray!10}
Standard FT + PSA & \textbf{17.18} & 17.30 & 21.80 & 25.73\\
\rowcolor{gray!10}
Recovery-aware FT + PSA & 16.05 & \textbf{17.33} & 20.50 & 23.93\\
\rowcolor{gray!10}
CARL calibration + PSA & 14.98 & 17.13 & \textbf{29.08} & \textbf{34.23}\\
\bottomrule
\end{tabular}
\end{table}

\paragraph{Results.}
Table~\ref{tab:alljoined} shows that CARL outperforms both FT baselines with 2,000 and 5,000 calibration pairs. With 5,000 pairs, it achieves 34.23\% Top-1, exceeding Standard FT + PSA and Recovery-aware FT + PSA by 8.50 and 10.30 percentage points, respectively. Both gains over the FT baselines are larger than those at 2,000 pairs. With 200 pairs, Top-1 accuracy is similar across the three methods; without paired data, Standard + PSA and Recovery-aware + PSA achieve higher Top-1 accuracy than CARL + PSA.

We also compare the three source-training strategies using the same target-rotation learner and PSA, with all feature extractors frozen. With 2,000 calibration pairs, Standard and Recovery-aware source training achieve 18.40\% and 17.33\% Top-1, respectively, compared with 29.08\% for calibration-aware source training. This comparison supports the contribution of calibration-aware source training under the same target-adaptation procedure. \textbf{These results support CARL's effectiveness in calibration-assisted deployment on a second EEG dataset.}

\subsection{Variation across target subjects}\label{supp:subject_variation}
\begin{figure}[t]\centering
\includegraphics[width=\linewidth]{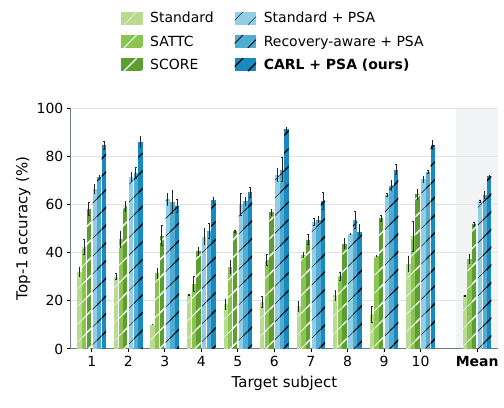}
\caption{\textbf{Retrieval across target subjects.} Label-free THINGS-EEG2 results using the same adapted DTHA backbone. Green bars represent baselines; blue bars represent methods that use CARL and/or PSA. For each subject, bars and error bars show the mean and sample SD across 3 seeds, respectively.}
\label{fig:subject_methods}\end{figure}

The seed-level statistics in Table~\ref{tab:main} of the main paper assess sensitivity to training randomness. Figure~\ref{fig:subject_methods} instead examines differences across target subjects. Using the same backbone, CARL + PSA outperforms our SCORE implementation for all 10 subjects. However, substantial performance differences between subjects remain, as they do for the baselines. Higher average retrieval accuracy therefore does not eliminate variation across subjects, which remains an open challenge.

\subsection{PSA components and temperature}\label{supp:psa_additional}
Table~\ref{tab:fullcomponents} supplements Table~\ref{tab:psa} of the main paper with seed-level statistics and fixed-temperature controls. PSA achieves higher retrieval accuracy with 8 rounds than with 1 at all three calibration budgets. Soft matching also outperforms hard one-to-one matching with 0 or 200 calibration pairs. Even without column balance, PSA achieves higher Top-1 accuracy than SCORE's coordinate recovery on the same CARL features: 58.17\% versus 50.40\% without calibration pairs (Tables~\ref{tab:fullcomponents} and~\ref{tab:deployment_controls}). Section~\ref{supp:deployment_scope} tests this variant beyond the one-query-per-image benchmark.

Temperature controls how broadly correspondence weights are distributed. The best fixed temperature among those tested decreases from 0.05 to 0.035 to 0.02 as the calibration budget increases. This pattern supports distributing weights across more candidates when initial correspondences are uncertain and concentrating them when paired calibration improves alignment. The decreasing schedule provides a common compromise across budgets, although fixed temperatures can achieve higher accuracy in individual settings. With 2,000 pairs, hard matching also outperforms the default soft matching.
\begin{table}[t]
\centering\footnotesize
\setlength{\tabcolsep}{1.5pt}\renewcommand{\arraystretch}{1.08}
\caption{\textbf{PSA components and entropy regularization.} THINGS-EEG2 Top-1 (\%). Subscripts give the sample SD across 3 seeds, with LOSO folds averaged within each seed. Full PSA uses $\eta_k=\max(0.05\cdot0.7^k,0.02)$.}
\label{tab:fullcomponents}\label{tab:eta_sensitivity}
\begin{tabular*}{\linewidth}{@{\extracolsep{\fill}}lrrr@{}}
\toprule
Variant & No pairs & 200 pairs & 2,000 pairs\\
\midrule
\textbf{Full PSA} & $\mathbf{71.72}_{\pm 0.31}$ & $\mathbf{82.15}_{\pm 0.18}$ & $\mathbf{89.27}_{\pm 0.50}$\\
1 round & $56.78_{\pm 0.54}$ & $73.42_{\pm 1.02}$ & $87.17_{\pm 0.31}$\\
Independent correspondence & $65.12_{\pm 0.55}$ & $74.05_{\pm 0.95}$ & $82.57_{\pm 0.84}$\\
Hard one-to-one matching & $57.78_{\pm 1.18}$ & $74.08_{\pm 0.86}$ & $91.55_{\pm 0.35}$\\
Row-only PSA & $58.17_{\pm 0.18}$ & $68.53_{\pm 0.64}$ & $77.82_{\pm 0.42}$\\
No moment matching & $70.72_{\pm 1.50}$ & $80.67_{\pm 1.42}$ & $88.17_{\pm 0.38}$\\
No terminal refit & $71.38_{\pm 0.45}$ & $81.08_{\pm 0.41}$ & $87.70_{\pm 0.13}$\\
\midrule
Fixed $\eta_k=0.02$ & $70.48_{\pm 1.73}$ & $81.80_{\pm 1.06}$ & $90.57_{\pm 0.36}$\\
Fixed $\eta_k=0.035$ & $73.37_{\pm 0.26}$ & $82.63_{\pm 0.21}$ & $88.93_{\pm 0.38}$\\
Fixed $\eta_k=0.05$ & $74.97_{\pm 0.73}$ & $82.12_{\pm 0.64}$ & $87.20_{\pm 0.35}$\\
\bottomrule
\end{tabular*}
\end{table}

\section{CARL's mechanism and applicability}\label{supp:meg}
The main paper examines CARL's mechanism through representation analysis. Here we define the representation measures and compare THINGS-EEG2 and THINGS-MEG using retrieval on source subjects' test splits and the quality of PSA correspondences. These analyses examine how CARL works and where its benefits apply.

\subsection{Representation measures}\label{supp:source_alignment}
We describe the two representation measures used in Fig.~\ref{fig:mechanism} of the main paper and compare EEG and MEG using these measures in Table~\ref{tab:meg_diagnostics}.

\paragraph{Effective dimension of encoder outputs.}
For each source subject, we extract EEG/MEG features from the two encoders paired with CLIP and DINOv2, using the subject's test split. For each stimulus, we normalize the feature vectors from both encoders and concatenate them with equal weight. We then center the resulting vectors across stimuli. From the normalized covariance eigenvalues $p_j$, we compute $d_{\rm eff}=\exp(-\sum_jp_j\log p_j)$~\cite{supp-roy2007effective}. A larger value indicates a higher effective dimension, with feature variance distributed across more directions. We use this measure to describe feature geometry and consider it alongside retrieval after alignment when assessing suitability for calibration. This measure is computed separately for each source subject using encoder outputs before subject-specific rotation. We average the resulting values over source subjects within each model, then over LOSO folds and seeds.

\paragraph{Same-stimulus retrieval across source subjects.}
We assess whether responses to the same stimulus can be matched across source subjects using their test splits. For each LOSO model, we use one source subject's EEG/MEG features as queries and another source subject's features for the 200 test stimuli as candidates. Similarities are averaged across the two feature spaces. For CARL, we apply each source subject's learned rotation to that subject's encoder outputs; for Standard, we use the encoder outputs directly. We report Top-1 accuracy averaged over all ordered pairs of distinct source subjects, LOSO folds, and seeds.

\subsection{Image retrieval on source subjects' test splits}\label{supp:meg_source}
We compare Standard and CARL on the source subjects' test splits across all LOSO folds and 3 seeds, without target-subject calibration or PSA. For CARL, we evaluate EEG/MEG-to-image retrieval before and after applying the learned subject-specific rotations. For each EEG/MEG--image pair, we average cosine similarities across the two feature spaces, using each model's own visual projections.

Direct retrieval from CARL's encoder outputs is less accurate than with Standard source training (Table~\ref{tab:meg_diagnostics}, \#2 vs.\ \#1). After applying the learned subject-specific rotations, CARL achieves higher image retrieval accuracy than Standard on both EEG and MEG (\#3 vs.\ \#1). These results support CARL's design of separating subject-specific orientation adjustment from stimulus-related alignment to reduce competing demands on the shared encoder. CARL prepares representations for subsequent calibration; better direct retrieval from encoder outputs is not guaranteed. The higher effective dimension (\#5) indicates that feature variance is distributed across more directions, while better same-stimulus retrieval across source subjects (\#6) indicates more accurate cross-subject matching after alignment.

Removing the learned rotations causes a relative accuracy loss of 61.5\% on MEG, compared with 45.2\% on EEG (\#4). Together, these results show that CARL improves retrieval on the source subjects' MEG test splits but relies more heavily on subject-specific rotations than it does on EEG.
\begin{table}[t]
\centering\footnotesize
\setlength{\tabcolsep}{2pt}\renewcommand{\arraystretch}{1.08}
\caption{\textbf{Source-subject retrieval and target-subject correspondence.} We evaluate retrieval on the source subjects' test splits without PSA. Target-subject results use CARL + PSA under label-free deployment. Relative loss (\#4) is $100\times(\#3-\#2)/\#3$. Correspondence accuracy (\#7) is the percentage of queries whose highest-weight candidate in $P_k$ is correct. All values except the effective dimension (\#5) are percentages.}
\label{tab:meg_diagnostics}
\begin{tabular*}{\linewidth}{@{\extracolsep{\fill}}llrr@{}}
\toprule
\# & Measure & EEG & MEG\\
\midrule
\multicolumn{4}{l}{\textit{Retrieval on source subjects' test splits: Top-1}}\\
1 & Standard & 70.18 & 48.65\\
2 & CARL, before source rotation & 46.18 & 24.74\\
3 & CARL, after source rotation & 84.26 & 64.31\\
4 & Relative loss without rotation & 45.2 & \textbf{61.5}\\
\midrule
\multicolumn{4}{l}{\textit{Source-subject measures: Standard $\to$ CARL}}\\
5 & \shortstack[l]{Effective dimension\\of encoder outputs} & $12.71\!\to\!24.61$ & $18.55\!\to\!37.24$\\
6 & \shortstack[l]{Same-stimulus Top-1\\(CARL after rotation)} & $52.07\!\to\!73.72$ & $18.10\!\to\!34.75$\\
\midrule
\multicolumn{4}{l}{\textit{Target-subject PSA: round $1\to8$}}\\
7 & Correspondence accuracy & $48.15\!\to\!71.48$ & $7.92\!\to\!8.46$\\
8 & Mean maximum weight per query & $53.68\!\to\!97.10$ & $33.51\!\to\!99.27$\\
9 & Retrieval Top-1 & $56.78\!\to\!71.72$ & $9.17\!\to\!8.54$\\
\bottomrule
\end{tabular*}
\end{table}

\subsection{Limits of CARL}\label{supp:meg_iterations}
The results in Sec.~\ref{supp:meg_source} support CARL's mechanism on both EEG and MEG, yet its label-free gains do not transfer to MEG. To understand this difference, we examine whether PSA can infer reliable EEG/MEG--image correspondences. Row~\#7 of Table~\ref{tab:meg_diagnostics} shows that, from round 1 to round 8, the fraction of queries whose highest-weight candidate in $P_k$ is correct rises from 48.15\% to 71.48\% on EEG, but only from 7.92\% to 8.46\% on MEG.

Correspondence weights become more concentrated in both datasets: the mean maximum weight per query increases from 53.68\% to 97.10\% on EEG and from 33.51\% to 99.27\% on MEG (\#8). Despite this concentration, MEG correspondence accuracy changes little, and retrieval Top-1 falls from 9.17\% after one round to 8.54\% after eight (\#9). These results indicate a limit of CARL: strong reliance on learned subject-specific rotations can leave the encoder outputs insufficiently aligned for reliable label-free refinement. With paired calibration data, known matches guide alignment for the target subject. CARL then achieves higher MEG retrieval accuracy than Standard under both paired calibration procedures (Table~\ref{tab:target_controls}).

\section{Gallery composition, query batches, and retrieval examples}\label{supp:deployment_scope}
Following prior work~\cite{supp-huang2026sattc,supp-cui2026score}, each EEG query in the main experiments corresponds to a distinct gallery image, giving a one-to-one correspondence between the two sets. Default PSA uses this structure through balanced row and column weights. This is only one possible retrieval setting. We therefore use THINGS-EEG2 to test PSA with additional candidate images, repeated targets, and incomplete query batches. Every query's true image remains in the gallery.

\paragraph{PSA without column constraints.}
For $n$ queries and $m$ images, the rows of $P_k$ represent queries and its columns represent images. Each entry is a soft correspondence weight. On the main benchmark, where $n=m$, the row constraint $P_k\mathbf1_m=\mathbf1_n$ gives each query total weight 1 across candidates. The column constraint $P_k^{\top}\mathbf1_n=\mathbf1_m$ gives each image total weight 1 across queries. Removing the column constraint from the same entropy-regularized similarity objective gives
\begin{equation}\label{eq:row_only_psa}
P_{k,ij}=\frac{\exp(S_{k,ij}/\eta_k)}{\sum_{\ell=1}^{m}\exp(S_{k,i\ell}/\eta_k)}.
\end{equation}
Here $S_{k,ij}$ is the similarity score between query $i$ and image $j$, and $\eta_k$ controls how concentrated the correspondence weights are. This row-wise softmax replaces Sinkhorn normalization and allows $n\ne m$. A query can retain multiple candidates, and several queries can favor the same image without a limit on its total weight. Weighted orthogonal fitting and progressive refinement are unchanged.

\paragraph{Column-capacity extension.}
This extension addresses cases where the gallery contains more images than there are queries and each query corresponds to a different image. Additional images have no corresponding queries, so they should not be forced to receive the same total weight. Capacity PSA (Table~\ref{tab:gallery}) retains row normalization and replaces the column equality $\sum_iP_{k,ij}=1$ with the capacity bound $\sum_iP_{k,ij}\leq1$ on weights from real queries. It thus retains competition between queries for the same candidate. Row-only PSA removes this cap, also allowing multiple queries to concentrate their weights on the same image when targets repeat. For $m>n$, we implement the capacity constraint by adding an auxiliary row during Sinkhorn normalization. The auxiliary row supplies the weight needed to bring each image column's total to 1, contributing $m-n$ overall. Real queries therefore need not cover every gallery image. This row has no EEG features and is removed before fitting the map.

\subsection{Expanded galleries}\label{supp:gallery}
\paragraph{Evaluation setup.}
We retain 200 EEG queries and expand the gallery to 700, 1,200, or 1,854 images. We sample additional images from source-training concepts, with one image per selected concept, using 3 fixed draws. Query and candidate orders are shuffled. With paired calibration, we learn a target rotation from 200 pairs and keep it fixed across gallery sizes.

\paragraph{Results.}
Table~\ref{tab:gallery} shows that row-only PSA outperforms SCORE's coordinate recovery at every gallery size under label-free deployment and with 200 calibration pairs. At 1,854 candidates, Top-1 increases from 15.66\% to 18.33\% without pairs and from 25.43\% to 26.78\% with 200 pairs. \textbf{With no or few calibration pairs, PSA's retrieval gains extend to unequal query and gallery sizes without requiring a one-to-one correspondence between the two sets.}
\begin{table}[t]
\centering\footnotesize\setlength{\tabcolsep}{2pt}
\caption{\textbf{Retrieval with expanded galleries.} EEG Top-1 (\%) with 200 queries, averaged over 10 subjects and 3 seeds. At each calibration budget, all methods use the same initial EEG and image features from the CARL model.}
\label{tab:gallery}
\begin{tabular*}{\linewidth}{@{\extracolsep{\fill}}rlrrrr@{}}
\toprule
&& \multicolumn{4}{c}{Gallery size}\\
\cmidrule(lr){3-6}
\shortstack[r]{Calibration\\pairs} & Method & 200 & 700 & 1,200 & 1,854\\
\midrule
0 & Coord. recovery & 50.40 & 27.87 & 20.37 & 15.66\\
0 & Row-only PSA & 58.17 & 31.72 & 23.67 & 18.33\\
0 & Capacity PSA & 71.72 & 34.03 & 24.91 & 19.00\\
\midrule
200 & Coord. recovery & 64.03 & 40.74 & 32.06 & 25.43\\
200 & Row-only PSA & 68.53 & 42.97 & 33.19 & 26.78\\
200 & Capacity PSA & 82.15 & 44.43 & 33.57 & 26.86\\
\bottomrule
\end{tabular*}
\end{table}

\subsection{Repeated targets and incomplete query batches}
\label{supp:psa_flexibility}
\begin{figure}[t]\centering
\includegraphics[width=\linewidth]{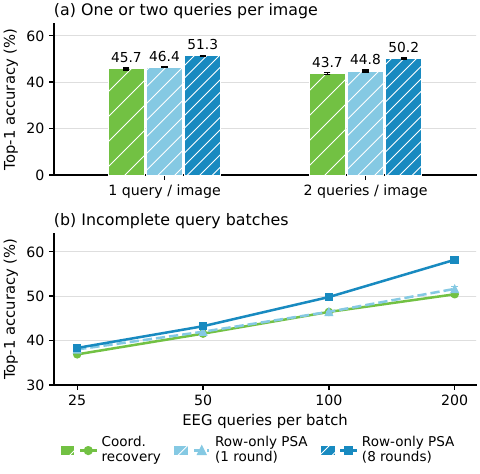}
\caption{\textbf{Label-free retrieval with repeated targets and incomplete query batches.} SCORE's coordinate recovery and 1- and 8-round row-only PSA use identical features from CARL. (a) Each batch contains 200 queries: one for each of 200 images or two for each of 100 images. Each query is the average of 40 EEG trials. (b) Batch sizes range from 25 to 200 queries; each query is the average of 80 EEG trials. All galleries contain 200 images. Error bars show the sample SD across 3 seeds, after averaging accuracy over 10 subjects for each seed.}
\label{fig:psa_flexibility}\end{figure}

Beyond gallery expansion, we test PSA with repeated targets and with only a subset of queries available. A query batch is the set of EEG queries jointly aligned in one PSA run. All experiments below use the full 200-image gallery without calibration pairs.
\paragraph{Repeated targets.}
For each stimulus image, we split its 80 EEG trials into two disjoint groups of 40 and average each group to obtain 2 queries. The 200 images thus provide 400 queries. Figure~\ref{fig:psa_flexibility}(a) compares two conditions constructed from this pool: \emph{1 query per image} for 200 images, or \emph{2 queries per image} for 100 images. Each PSA run therefore uses 200 queries in both conditions, allowing us to examine the effect of repeated targets.

\paragraph{Incomplete batches.}
Figure~\ref{fig:psa_flexibility}(b) shows PSA's performance when queries cover only part of the gallery. Each query is the average of all 80 EEG trials for one image. Each PSA run jointly aligns 25, 50, 100, or 200 queries with distinct target images. The 200-query condition covers the full gallery, while smaller batches cover only a subset.

\paragraph{Results.}
We compare SCORE's coordinate recovery with 1- and 8-round row-only PSA using the same EEG and image features from the CARL model. With 2 queries per image, 8-round PSA reaches 50.19\% Top-1, compared with 44.76\% for 1-round PSA and 43.70\% for coordinate recovery. Eight-round PSA also outperforms both at every tested batch size. \textbf{Without column constraints, 8-round PSA benefits from progressive refinement and outperforms SCORE's coordinate recovery in both settings.}

\subsection{Additional retrieval examples}
\label{supp:qualitative}

\begin{figure*}[p]\centering
\includegraphics[width=\textwidth]{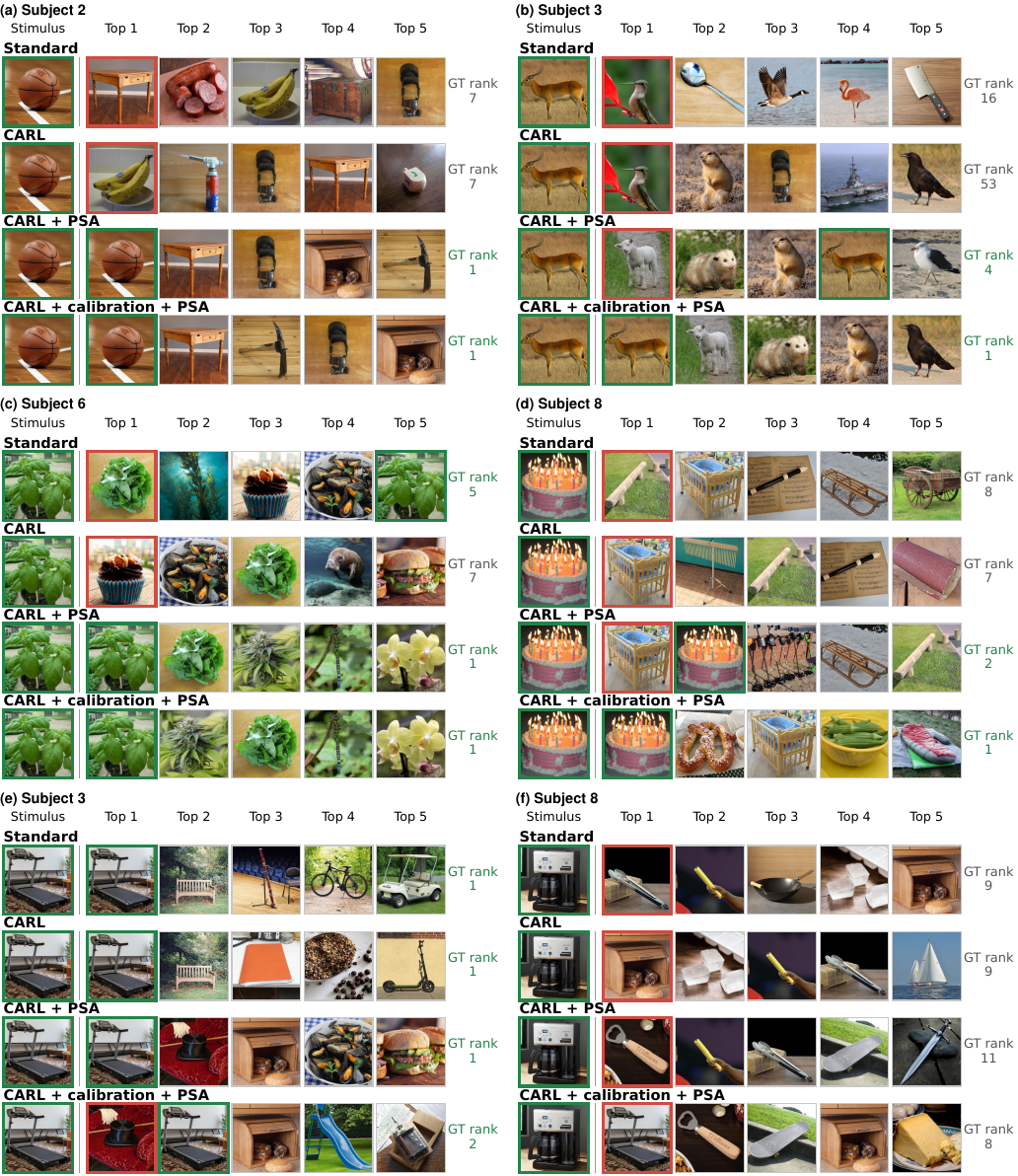}
\caption{\textbf{Successful and unsuccessful calibration examples.} From top to bottom, the rows show Standard, CARL, CARL + PSA, and CARL with paired calibration followed by PSA. Green borders mark the true image; red borders mark an incorrect Top-1. True-image ranks appear at right. Examples use seed 2025 and 200 candidate images; paired calibration uses 2,000 pairs. Panels (a--d) are successful examples, and (e--f) show failures.}
\label{fig:qualitative_more}\end{figure*}

Figure~\ref{fig:qualitative_more} supplements the main paper with 4 successful examples and 2 failures. In (a) and (c), PSA moves the true image to rank 1. Adding paired calibration before PSA moves the true image from rank 4 to 1 in (b) and from rank 2 to 1 in (d).

The retrieved candidates also reflect semantic and visual similarities. After paired calibration and PSA, all Top-5 candidates in (b) are animals, with a similarly posed goat ranked second. In (c), most candidates are plants or green natural objects, while some candidates in (d) share repeated shapes or textures across object categories. In (e), paired calibration changes a correct Top-1 result to an incorrect one; in (f), the true image remains outside the Top-5 throughout. Together, these examples illustrate the retrieval benefits of combining CARL with subsequent calibration in the DTHA framework.
{\small
\pdfbookmark[1]{References}{supp-references}

}
\clearpage
\end{document}